\documentclass[times, preprint, 10pt]{elsarticle}

\usepackage{amsmath,amssymb}
\usepackage{graphicx}
\usepackage{multirow}
\usepackage{booktabs}
\usepackage{tabularx}
\usepackage{float}
\usepackage[font=footnotesize, labelfont=bf]{caption}
\usepackage{hyperref}

\journal{Pattern Recognition}

\begin{document}

\begin{frontmatter}

\title{ReasonGrasp: Grounded Vision-Language Reasoning for Constraint-Aware and Multi-Stage Task-Oriented Grasping}

\author{Shayan Ahmadi\fnref{equal_contrib}}
\author{Amir Arsalan Nematollahi\fnref{equal_contrib}}
\author{Mehdi Tale Masouleh\corref{cor1}}
\ead{m.t.masouleh@ut.ac.ir}
\author{Ahmad Kalhor}

\cortext[cor1]{Corresponding author}
\fntext[equal_contrib]{These authors contributed equally to this work.}

\affiliation{organization={School of Electrical and Computer Engineering, University of Tehran},
            city={Tehran},
            country={Iran}}

\begin{abstract}
Vision-Language Models (VLMs) offer advanced semantic reasoning for task-oriented robotic grasping but frequently fail in physical execution due to spatial and mechanical hallucinations. This paper introduces a hybrid reasoning framework that bridges high-level semantic logic with low-level geometric precision. The architecture operates across four sequential stages. First, a VLM evaluates scene feasibility and plans pre-grasp operations. Second, open-vocabulary segmentation models isolate the target and generate geometric grasp candidates. Third, the generated grasp candidates are overlaid on the scene image, grounding the second VLM's reasoning in physically instantiated grasp options and enabling it to select the most suitable candidate based on task requirements, safety constraints, and physical affordances. Finally, a convolutional neural network predicts the physical stability of the remaining candidates for stable execution. Evaluated on a custom 6-DOF Delta parallel robot platform across 88 offline instances and 124 independent physical trials, the framework achieves a 90\% perception success rate and an 82\% physical execution success rate on standard task-oriented grasping. In complex scenarios requiring constraint-aware reasoning and sequential pre-grasp operations, the system maintains perception success rates of 87.5\% and 91.67\%, respectively, alongside real-world grasp execution rates of 83.33\% for constraint-aware reasoning grasping and 75.00\% for pre-grasp operation grasping. By delegating spatial regression to dedicated geometric vision engines and grounding VLM reasoning in explicitly generated grasp candidates, the proposed architecture mitigates spatial hallucination while enabling task-aware grasp selection for autonomous physical manipulation.
\end{abstract}

\begin{highlights}
\item Hybrid framework bridges VLM semantic reasoning with geometric grasp proposal.
\item Grounded visual gatekeeping eliminates VLM spatial hallucinations in manipulation.
\item Multi-stage pipeline plans sequential pre-grasp relocations in complex scenes.
\item Achieves 90\% perception success and 82\% physical execution on a parallel Delta robot.
\item Sustains 87.5\% reasoning success under thermal hazards and spatial constraints.
\end{highlights}


\end{frontmatter}


\section{Introduction}\label{Introduction}
\begin{figure}[!t]
		\vspace{0.1cm}
		\centering
		\includegraphics[width=0.88\linewidth, height=6.2cm, keepaspectratio]{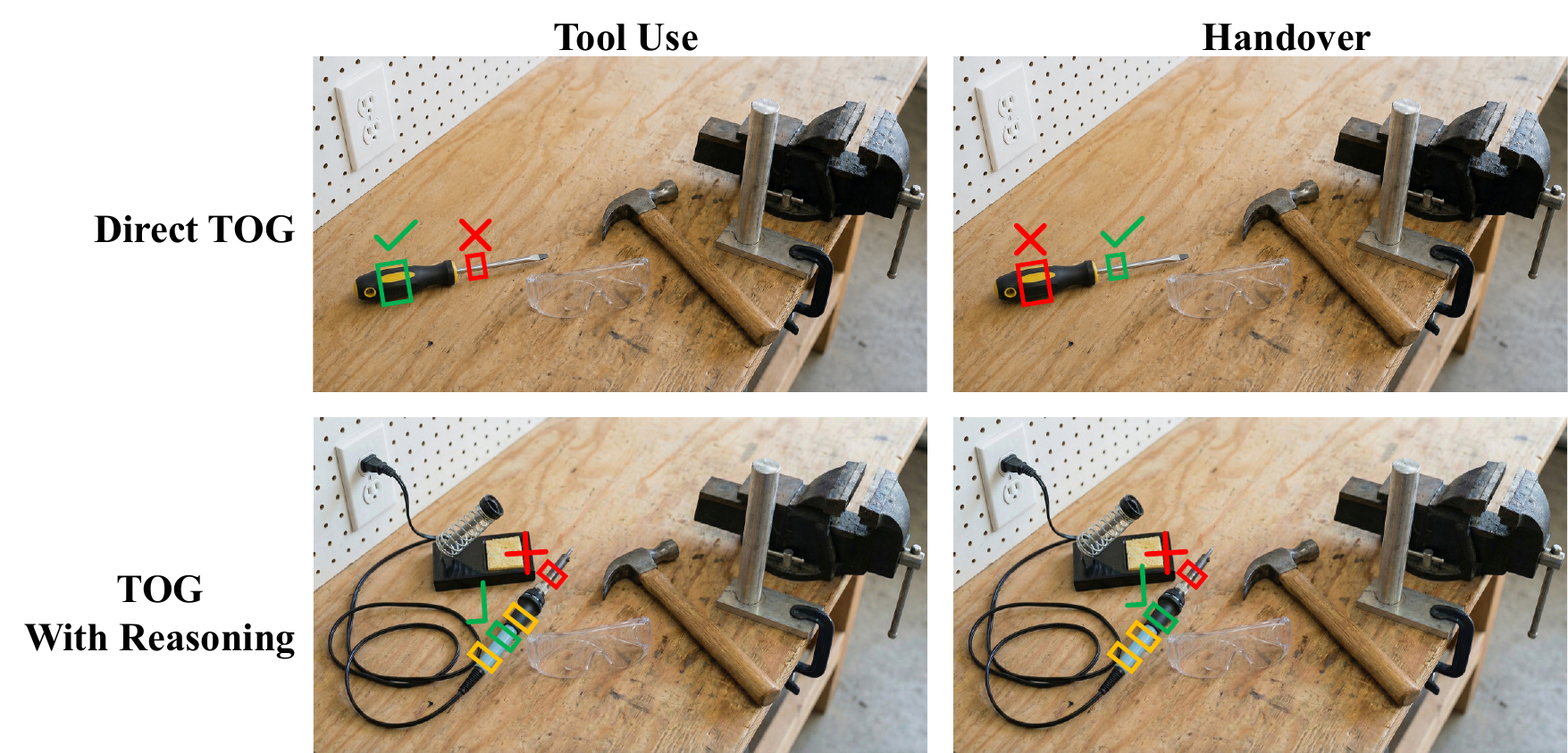}
		\caption{Comparison of Direct Task-Oriented Grasping (TOG) and TOG with Semantic Reasoning. While purely geometric systems (top) successfully navigate simple tools like screwdrivers, they fail to account for implicit hazards. A reasoning-based approach (bottom) integrates contextual constraints, such as the thermal hazard of a soldering iron tip, to prevent unsafe grasp configurations during human-robot handovers.}
		\label{fig:motivation_tog}
	\vspace{-0.2cm}
	\end{figure}

	The successful integration of autonomous robotic systems into human-centric environments is fundamentally predicated upon the capability of these platforms to interact with everyday objects safely and purposefully. While significant potential for the execution of diverse household and industrial operations, such as part assembly or kitchenware cleaning, is unlocked by endowing robots with near-human-level tool manipulation capabilities, operating within dynamic and unstructured spaces remains a formidable challenge~\cite{tang2025foundationgrasp}. As a foundational skill, autonomous agents must initially grasp tools in a configurationally compatible manner before executing specific downstream goals, a process formally defined as task-oriented grasping (TOG)~\cite{kokic2020learning, fang2020learning}. If task-incompatible grasping strategies are executed, the success of subsequent manipulation operations is inevitably compromised. Furthermore, executing geometrically valid but contextually inappropriate grasps introduces severe physical risks to human operators. Fig. \ref{fig:motivation_tog} illustrates this fundamental limitation. In standard task-oriented grasping (Direct TOG), a system relies entirely on geometric affordances; it correctly grasps a screwdriver by the handle for tool use and by the shaft for a human handover. However, when confronted with a soldering iron, geometric logic fails. A purely geometric system identifies the metal shaft as a valid handover grasp, ignoring the extreme thermal hazard. To ensure safe execution in open-world environments, robotic agents require advanced semantic reasoning (TOG with reasoning) to dynamically override geometrically valid candidates based on implicit contextual constraints such as object temperature and human safety.
	
	In practical deployments, robotic platforms must generalize task-oriented grasping skills to novel object classes and unobserved tasks~\cite{tang2023graspgpt}. Early knowledge-driven approaches incorporated semantic priors via Bayesian networks or structured graphs to model functional relationships between objects and tasks~\cite{Antanas2019}, while the TaskGrasp framework formalized these relationships over structured semantic knowledge graphs~\cite{murali2021same}. However, because these systems are bounded by closed-world assumptions, they suffer severe performance degradation when encountering novel out-of-distribution concepts~\cite{tang2025foundationgrasp}. To overcome these closed-set bottlenecks, recent paradigms leverage the vast open-ended knowledge embedded within foundation models, including Vision-Language Models (VLMs) such as MiniGPT-4~\cite{zhu2024minigpt, sapkota2025vision} and visual prompt-based architectures~\cite{fangandliu2024moka}. By pre-training on web-scale multimodal corpora, VLMs extract open-ended semantic concepts that enable autonomous agents to interpret unconstrained user commands and plan manipulation tasks in dynamic settings.
	
	Leveraging emergent commonsense reasoning and macro-level intent analysis, architectures such as FoundationGrasp, GraspMolmo, ThinkGrasp, and OVAL-Grasp execute complex cognitive tasks, including affordance recognition and sequential planning. Specifically, spatial-semantic grounding architectures such as FoundationGrasp and GraspMolmo~\cite{tang2025foundationgrasp, pmlr-v305-deshpande25a, mirjalili2023lan} establish contextualized grasp poses, while cognitive reasoning models including ThinkGrasp and OVAL-Grasp~\cite{qian2024thinkgrasp, tong2025oval, Li_2025_146421} orchestrate high-level task plans. Furthermore, within human-robot interaction contexts, these models evaluate object properties and functional affordances beyond simple physical stability, incorporating downstream safety constraints into task plans~\cite{fang2020learning, chen2026generalizable}. However, when targets are physically obstructed or contained, the functional grasp region is initially inaccessible, necessitating intermediate pre-grasp relocations prior to primary task execution.
	
	Despite these advances, a fundamental gap remains when applying VLMs directly to physical manipulation in continuous 3D space~\cite{li2023blip}. Because foundation models are pre-trained on web-scale 2D vision-text corpora, they lack low-level spatial geometry and contact physics. Consequently, standalone VLMs suffer severe spatial and mechanical hallucinations, predicting ungrounded grasp parameters and failing to ensure kinematic feasibility or physical safety during execution~\cite{pmlr-v305-deshpande25a, iwase2025zerograsp, Li_2025_146421}.
	
	Consequently, the advancement of autonomous robotics in the contemporary era is heavily predicated upon the development of hybrid, integrated architectures through which the divide between high-level semantic logic and low-level physical execution is systematically bridged. To comprehensively address these intertwined requirements, an innovative and hierarchical framework is designed and introduced in this paper.
	
	The primary contributions of this work are twofold. First, we propose a multi-stage hybrid architecture that combines the semantic reasoning capabilities of Vision-Language Models with deterministic geometric grasp generation and physical stability prediction, grounding VLM reasoning in executable grasp candidates while mitigating spatial and mechanical hallucinations. Second, we introduce a reasoning framework for complex task-oriented grasping that extends beyond direct target selection by incorporating scene feasibility assessment, ambiguity resolution, self-correction, constraint-aware reasoning, and sequential pre-grasp planning. The framework autonomously evaluates human requests and the current scene to determine whether intermediate manipulation steps are required before executing the final task, enabling robust operation under safety constraints, physical affordances, and previously unseen scenarios.
	
	Through this architecture, the complete manipulation process is covered across multiple operational layers, ranging from low-level iterative kinematic corrections, through intermediate real-time grasp quality evaluations via multimodal deep learning, to high-level task-oriented reasoning guided by vision-language models. 
	
	The remainder of this paper is structured as follows. Section~\ref{Related Work} reviews related literature in task-oriented grasping and foundation models for robotics. Section~\ref{Methodology} details the multi-stage design and implementation of the proposed semantic reasoning framework. Section~\ref{Setup and Eval} describes the experimental setup, benchmark datasets, baseline configurations, and evaluation metrics. Section~\ref{Results and Discussion} presents the quantitative ablation results, qualitative error analyses, physical platform validations, and system inference consistency outcomes. Finally, Section~\ref{Conclusion} concludes the paper and outlines future research directions.
	
	\section{Related Works}\label{Related Work}
	
	To contextualize the proposed reasoning framework, this section reviews prior literature across two primary domains. First, we examine the evolution of task-oriented grasping, tracing the transition from early geometric and closed-set semantic methods to modern task-aware pipelines. Second, we evaluate the integration of foundation models in robotics, discussing both their cognitive planning capabilities and their structural limitations regarding physical grounding and spatial hallucination.
	
	\subsection{Task-Oriented Grasping}\label{Task-Oriented Grasping}
	In complex environments and human-robot interaction scenarios, pure physical stability solves only a fraction of the object manipulation problem. In many task-oriented manipulation scenarios, grasp selection cannot be determined solely by object geometry; relying exclusively on geometric properties often proves insufficient. Instead, successful execution requires rigorous semantic reasoning about contextual factors such as object temperature, human interaction dynamics, and intended downstream use. Recent investigations utilizing task-oriented evaluation frameworks, such as the TD-TOG dataset \cite{holomjova2025td}, alongside architectures like GraspCLIP \cite{10342268}, demonstrate that neglecting task grounding inevitably leads to failure in subsequent manipulation stages. Successful execution is therefore strictly predicated on a profound understanding of tool functionalities.
	
	Early attempts to contextualize grasping within manipulation pipelines relied on classical task wrench space analysis or mapped object-task-grasp relationships from isolated training datasets~\cite{fang2020learning}. However, because these systems lacked external knowledge priors, they struggled to generalize across diverse open-world objects. To address this, researchers integrated semantic knowledge bases using Bayesian models and probabilistic logic alongside affordance keypoint priors. To standardize knowledge-driven grasping, the TaskGrasp dataset and its associated knowledge graph were introduced alongside GCNGrasp~\cite{murali2021same}, establishing a structured benchmark for generalizing across known semantic concepts.
	
	Despite the structured advantages of knowledge graphs, architectures like GCNGrasp remain bounded by closed-set semantics and frequently fail when encountering novel out-of-graph concepts. To process open-ended real-world environments, more recent frameworks have integrated open-vocabulary foundation models and large language models~\cite{tang2025foundationgrasp, tang2023graspgpt}. However, these foundation-model-driven approaches still heavily rely on the TaskGrasp benchmark, which restricts their pretraining to simplistic scenes with limited task diversity~\cite{murali2021same}. Other networks extracting regions of interest extract only object-level semantics rather than precise task-level grounding. To address the disconnection between scene-level semantics and specific downstream applications, recent frameworks like FlexLoG have been proposed to unify scene-level and target-oriented grasping~\cite{XIE2026112088}. By integrating both global heatmaps and local visual-language grounding within a flexible guidance module, such approaches enable robust, target-centric grasp generation across varied real-world environments. Collectively, these architectural and dataset-level constraints highlight a critical need for advanced synthetic data generation pipelines, diverse task specifications, and algorithms capable of robust complex scene comprehension.
	
	\subsection{Foundation Models in Robotics}\label{Foundation Models in Robotics}
	The emergence of foundation models has initiated a new phase in task-oriented grasping by linking visual perception directly to functional object affordances. While earlier learning-based methods encoded affordances implicitly, recent systems leverage the vast open-ended knowledge of large language and vision-language models (VLMs) for explicit semantic reasoning. However, many initial applications relied on pretrained VLMs strictly for visual grounding. For example, LAN-grasp \cite{mirjalili2023lan} focuses primarily on identifying functional parts to determine "where to grasp," often neglecting the physical mechanics of "how to grasp." Furthermore, foundation-driven methods like GraspCLIP \cite{10342268} remain restricted to 2D planar environments. To address these spatial limitations, FoundationGrasp \cite{tang2025foundationgrasp} optimizes 6-DoF task-oriented grasps directly in 3D space. To further unify visual grounding with motion execution, the VLAff framework \cite{oh2026vlaff} extracts cross-modal actionable affordances from large-scale egocentric human videos, generating unified visual heatmaps, 6-DoF grasp poses, and motion trajectories to map natural language instructions directly into executable 3D robotic actions. This capacity for zero-shot text-prompted execution has also been expanded to complex unstructured domains, such as agricultural harvesting, where frameworks like SPAF integrate dual-stream encoding with the Segment Anything Model 2 (SAM2)~\cite{FAN2026113836}. This specific integration allows multi-DOF robotic manipulators to perform end-to-end, open-set selective grasping without requiring crop-specific retraining. Moreover, the challenge of severe partial observation in open-world environments is addressed by Task-Oriented Shape Completion (TOSC) architectures, which utilize the zero-shot functional understanding of foundation models to predict task-relevant contact regions and generate dexterous grasps via conditional flow-matching \cite{wu2026tosc}. Similarly, foundation models have been integrated with diffusion processes to estimate the center of gravity in unknown objects with uneven mass distributions, thereby mitigating postural instability during physical manipulation \cite{xiangli2026foundation}.
	
	Concurrently, the capacity of language models for complex planning and intent analysis has been demonstrated by frameworks such as ThinkGrasp \cite{qian2024thinkgrasp} and OVAL-Grasp \cite{tong2025oval}. Other approaches transform semantic reasoning into structured visual and neuro-symbolic planning problems. MOKA \cite{fangandliu2024moka} utilizes explicit visual prompting to align object functions with free-form commands, while GraspMolmo \cite{pmlr-v305-deshpande25a} instruction-tunes enhanced VLMs to generate stable, task-aware grasp points through contextualized spatial reasoning. To achieve zero-shot open-world execution without task-specific fine-tuning, the GRASP framework \cite{andreyev2026bounding} employs pretrained VLMs to translate natural language prompts into neuro-symbolic goal states grounded through bounding-box detection pipelines. Similarly, the TGDF framework \cite{WANG202615} combines foundation-level task and scene comprehension with dense candidate perception to filter unique task-specific grasp poses in novel unconstrained environments. Furthermore, to ensure future task-relevant dynamics are considered before action execution, frameworks such as ICoT-TALM have embedded implicit chain-of-thought reasoning into Vision-Language-Action (VLA) models~\cite{JING2026114060}. By predicting task-aware latent motions prior to generating robot actions, these approaches suppress irrelevant dynamics and enable strong zero-shot transferability to real-world control. To extend these capabilities to highly cluttered and dynamic scenes, hierarchical Vision-Language-Action (VLA) frameworks such as DexGraspVLA employ pre-trained VLMs as high-level planners and diffusion-based low-level controllers, mapping diverse multimodal inputs into domain-invariant representations to ensure robust dexterous grasping and failure recovery \cite{zhong2026dexgraspvla}. 
	
	In industrial smart manufacturing and Human-Robot Collaboration (HRC), geometric precision is addressed by frameworks such as VLM-PoseManip, which integrates semantic-spatial reasoning with diffusion-based 6D pose estimation and grasp quality evaluation for geometry-guided manipulation~\cite{WANG2026104508}. Complementary pipelines combine fine-tuned VLMs with monocular depth completion to resolve transparent object manipulation under complex visual backgrounds~\cite{robotics15070135}.
	
	Despite these achievements, current VLM-based systems face two critical structural limitations. First, most rely on open-loop architectures: when commands are ambiguous or obstacles block access, single-stage systems terminate without recovery. Second, standard VLMs consistently suffer from spatial and mechanical hallucinations~\cite{iwase2025zerograsp}, lacking the low-level geometric regression required to safely guide a physical manipulator~\cite{LI2026104370}. Overcoming these bottlenecks necessitates a hybrid architecture that integrates the semantic reasoning of VLMs with the geometric precision of dedicated vision engines, grounding decisions in physical affordances with an active multi-stage feedback loop.
	
	\section{Methodology: Task-Oriented Semantic Reasoning Framework}\label{Methodology}
	The proposed Task-Oriented Semantic Reasoning Framework is implemented as a multi-stage, sequential pipeline. As illustrated in the workflow diagram (Fig.~\ref{proposed_framework}), the system systematically filters the vast space of possible robotic actions through semantic and geometric evaluation layers alongside mechanical gates. The high-level workflow begins with a raw RGB image and a natural language user command; it ultimately culminates in the execution of a single, stable grasp. To ensure efficiency and accuracy, the architecture assigns specific processing responsibilities to components exclusively optimized for those tasks. The framework is divided into four main stages:
	
	\begin{figure}[t]
		\centering
		\includegraphics[width=\linewidth]{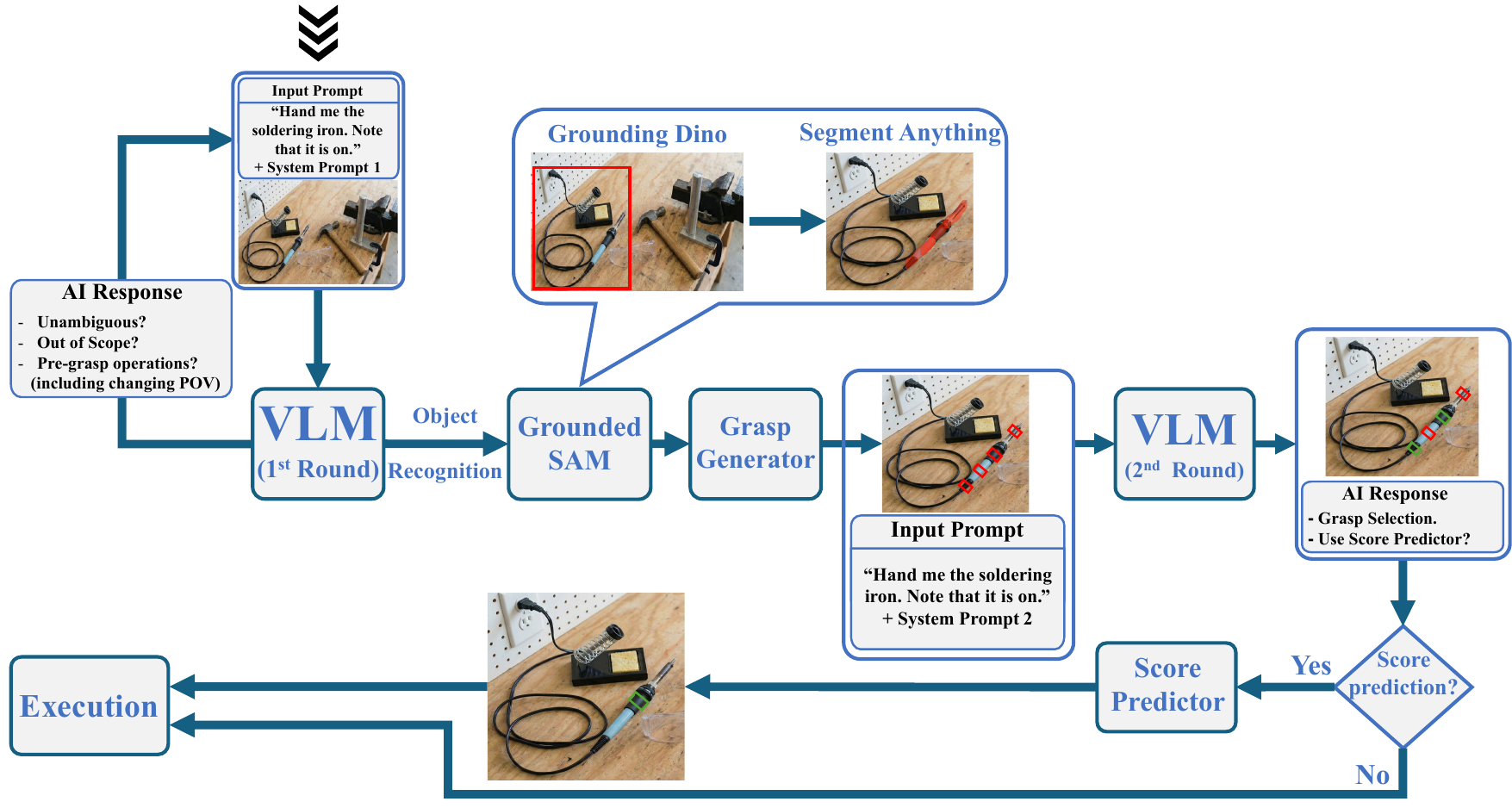}
		\caption[Overview of the Task-Oriented Semantic Reasoning Framework pipeline]{Overview of the proposed Task-Oriented Semantic Reasoning Framework pipeline. The workflow begins with the first-round VLM evaluating scene feasibility, prompt ambiguity, and required pre-grasp operations. Once validated, Grounded SAM (Grounding DINO and Segment Anything) isolates the target object to generate geometric grasp candidates. The second-round VLM performs semantic gatekeeping to enforce task safety and affordance constraints, and decides whether conditional routing to the CNN-based Score Predictor is required for physical stability ranking before final robotic execution.}
		\label{proposed_framework}
	\vspace{0.1cm}	
	\end{figure}
	
	\subsection{Stage 1: Scene Evaluation and Task Planning}\label{Stage 1: Scene Evaluation and Task Planning}
	The cognitive entry point of the system is the first round of the Vision-Language Model (VLM). Prior to any geometric calculations, the VLM receives a raw RGB image of the workspace alongside a natural language user prompt and a fixed system prompt. The VLM evaluates the clarity of the command. It also assesses its feasibility within the current scene in addition to the potential need for preliminary interventions. The output is strictly categorized into one of three definitive states:
	\begin{itemize}
		\item \textbf{Failure:} This flag is triggered if the user's command is "Ambiguous" or "Out of scope" given the visible objects. In these cases, the system halts to provide feedback; it prompts the user to supply a clearer command that specifies a visible, manipulable target object with a clear task intent. If the failure is due to a "Bad view" (i.e., the target object is only partially visible), the VLM leverages image dimension data provided in its system prompt to instruct the camera to move a specified number of pixels left, right, up, or down.
		\item \textbf{Pre-grasp needed:} If the target object is present but obstructed (such as by a taller object in the approach path, an item resting on top of it, a container lid, etc.), the VLM determines that a preparatory action is required. The original user task is stored in memory, and the VLM generates a modified task to clear the obstruction. Once this pre-grasp operation is executed, the workflow loops back to the beginning to process the updated scene alongside the original stored prompt.
		\item \textbf{Success:} When no ambiguities or obstructions are detected, the VLM outputs a success flag. It generates a reasoning message for the user confirming task comprehension and outlines the task specifications. Furthermore, it isolates the name and distinct visual features of the target object.
	\end{itemize}
	
	\subsection{Stage 2: Visual Grounding and Geometric Grasp Proposal}
	Following a "Success" state, the framework transitions from semantic reasoning to spatial isolation. The target object's name and visual features, which are provided by the VLM in the previous step, are passed to Grounding DINO~\cite{liu2024grounding}, which accurately draws a bounding box around the target. The image is then cropped and processed by the Segment Anything Model 2 (SAM 2)~\cite{ravi2025sam} to extract a pixel-level binary segmentation mask.
	
	After mask sanitization via morphological operations to ensure structural continuity, a geometric grasp generator is applied. Utilizing a geometric-based model~\cite{r1}, the system analyzes the 2D contour of the image to produce a diverse set of raw grasp proposals. Each candidate grasp is defined by its center coordinates ($c_x,c_y$) and gripper width ($w$), in addition to its orientation angle ($\theta$).
	
	\subsection{Stage 3: Semantic Gatekeeping and Strategy Formulation}
	In the third stage, the system initiates a second round with the VLM to perform grounded grasp candidate selection. The raw grasp proposals generated in the previous step are visually annotated onto the scene image and fed into the VLM alongside the original user prompt and a new, fixed system prompt. Rather than regressing spatial coordinates directly, the VLM inspects the instantiated proposals and selects the admissible candidates from the generated pool based on two primary evaluations:
	\begin{itemize}
		\item \textbf{Task Reasoning and Safety:} The VLM analyzes the object's physical characteristics (e.g., sharp blades, hot tips) and human interaction affordances to filter out grasps that are unsafe or contextually inappropriate.
		\item \textbf{Stability Strategy:} The model dictates whether the specific task requires a highly "stable" grasp or an intentionally "unstable" grasp (e.g., tilting an object to tip off dust). This decision generates a flag that directly controls the routing of the next workflow stage.
	\end{itemize}
	
	Formally, let $I \in \mathbb{R}^{H \times W \times 3}$ denote the input RGB scene image and $T$ represent the natural-language task prompt provided by the user. From the geometric stage, a set of $N$ raw grasp proposals is generated on the segmented target object:
	\begin{equation}
		\mathcal{G}(I) = \{g_1, g_2, \dots, g_N\},
	\end{equation}

	During semantic gatekeeping, the second VLM evaluates each candidate $g \in \mathcal{G}(I)$ against task intent, functional affordances, and safety constraints. This evaluation is modeled as a binary semantic filtering function $S_{\mathrm{sem}}(g \mid I, T) \in \{0, 1\}$, where $S_{\mathrm{sem}} = 1$ denotes that the candidate satisfies all semantic and safety constraints, and $0$ indicates an invalid or hazardous configuration. The admissible semantic grasp subset $\mathcal{G}_{\mathrm{sem}} \subseteq \mathcal{G}(I)$ is defined as:
	\begin{equation}
		\mathcal{G}_{\mathrm{sem}} = \left\{ g \in \mathcal{G}(I) \mid S_{\mathrm{sem}}(g \mid I, T) = 1 \right\}.
		\label{eq:semantic_filtering}
	\end{equation}
	
	\subsection{Stage 4: Physical Stability Ranking}
	When semantic filtering produces multiple viable stable grasp candidates ($|\mathcal{G}_{\mathrm{sem}}| > 1$), conditional routing feeds the subset $\mathcal{G}_{\mathrm{sem}}$ into the CNN-based Score Predictor~\cite{11551766}. The network computes a continuous physical stability score $S_{\mathrm{phys}}(g, I) \in [0, 1]$ for each proposal. The stable grasp candidate $g^*$ dispatched to the robot controller is selected by solving:
	\begin{equation}
		g^* = \underset{g \in \mathcal{G}_{\mathrm{sem}}}{\operatorname{arg\,max}} \; S_{\mathrm{phys}}(g, I).
		\label{eq:final_grasp}
	\end{equation}
	The grasp proposal that achieves the highest score
	(closest to 1) is selected as the safest, most physically
	sound option and is subsequently sent to the robotic
	platform for final execution. In cases where an intentionally "unstable" grasp strategy is dictated by the VLM (e.g., tipping an object) or when $|\mathcal{G}_{\mathrm{sem}}| = 1$, the Score Predictor is bypassed, and $g^*$ is directly assigned from the single identified candidate. The utilization of this block depends entirely on the stability flag generated by the VLM.
	
	By establishing this conditional pipeline, the proposed framework balances semantic intent with physical viability. Ultimately, this multi-stage filtering ensures that the generated grasps are not only conceptually aligned with user instructions but also mechanically sound for physical deployment. To rigorously validate the performance, safety, and generalization of this architecture, the following section details the hardware setup, dataset construction, evaluation metrics, and baseline comparisons used in our experiments.
	
	\section{Experimental Setup and Evaluation}\label{Setup and Eval}
	
	To validate the real-world viability and semantic reasoning capabilities of the proposed framework, a comprehensive experimental platform and evaluation benchmark were established. This section details the hardware modifications, dataset creation, evaluation metrics, and baseline models used for comparative analysis.
	
	\subsection{Robotic Platform Setup}
	The experimental setup utilizes a custom parallel Delta robot designed for task-oriented grasping and manipulation. To achieve the kinematic dexterity necessary for complex semantic operations, such as orientation-constrained tool handovers or pre-grasp obstacle clearing, the 3-DOF parallel robot platform is integrated with a custom 3-DOF gripper. Combining the translational motion of the Delta manipulator with the 3-DOF gripper module effectively converts the system into a full 6-DOF manipulator.
	
\begin{figure}[!t]
		\centering
		\includegraphics[width=0.85\linewidth]{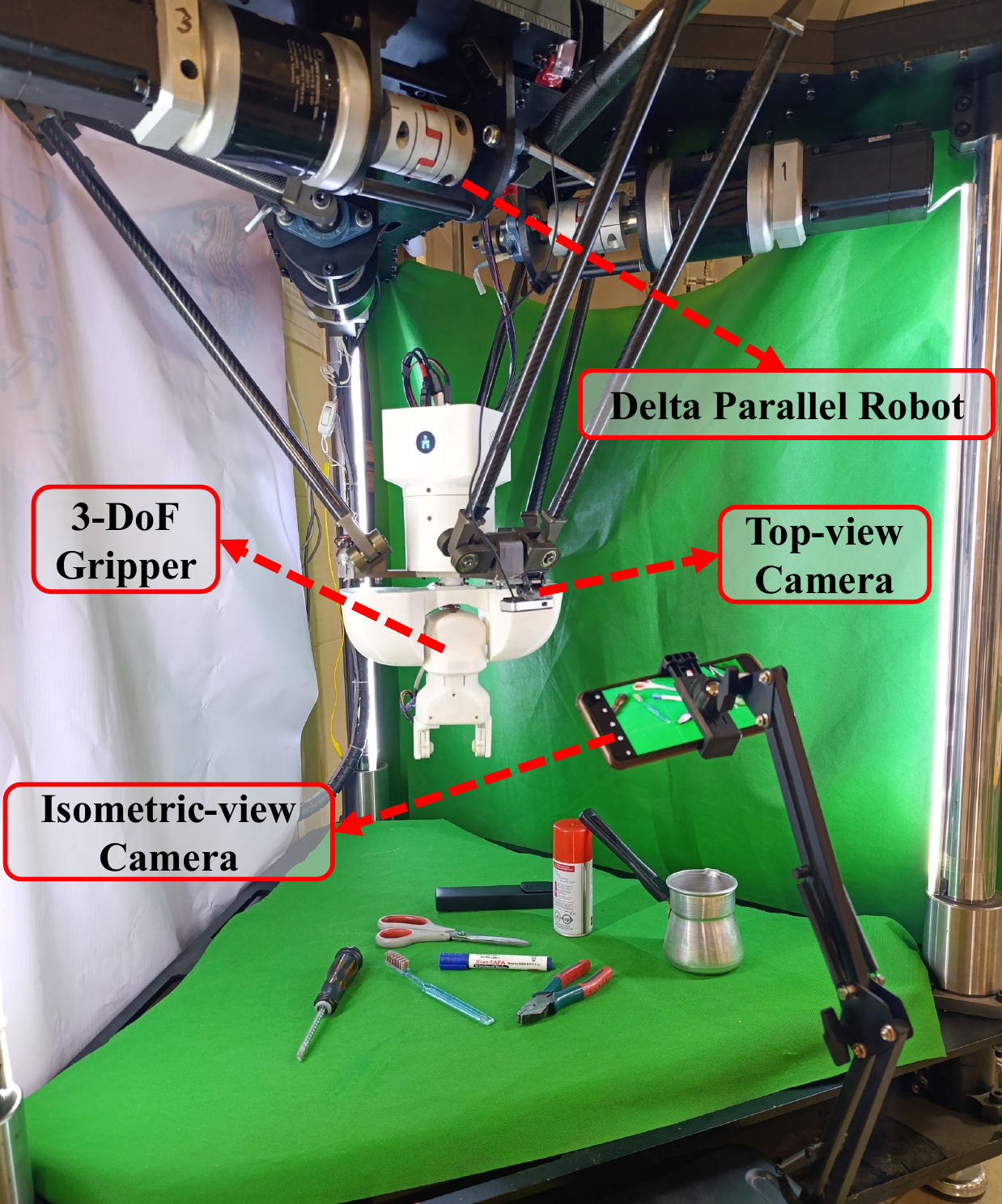}
		\caption{Experimental setup showing the custom Delta parallel robot integrated with a 3-DOF gripper module, a top-view camera for overhead scene analysis, and an isometric-view camera providing contextual perspective over the workspace.}
		\label{fig:delta_new_gripper}
	\vspace{-0.2cm}
	\end{figure}

	Visual feedback is captured using a dual-camera system consisting of a top-view camera mounted directly onto the end-effector for overhead workspace perception and an isometric-view camera positioned to capture side perspectives and environmental context. The physical platform, including the Delta manipulator, the 3-DOF gripper module, and the dual-camera configuration, is shown in Fig.~\ref{fig:delta_new_gripper}.
	
	\subsection{Evaluation Dataset Generation}\label{eval data gen}
	To systematically evaluate the framework across diverse operational conditions, a benchmark dataset consisting of 22 distinct workspace scenarios was designed. These scenarios are structured into three task domains:
	\begin{itemize}
		\item \textbf{Task-Oriented Grasping (10 scenarios):} Designed to evaluate foundational affordance-based grasping capabilities. These tasks focus primarily on identifying the correct target object affordance without requiring complex semantic reasoning, unlike the subsequent two categories that demand high-level reasoning and multi-step operation planning. To ensure a fair comparison against prior works, the target objects and tasks in this category were selected to align closely with standard benchmarks in the literature, specifically FoundationGrasp \cite{tang2025foundationgrasp}.
		\item \textbf{Constraint-Aware Reasoning Grasping (6 scenarios):} Designed to test task-specific affordance comprehension, safety constraint satisfaction, and dynamic tool-handling strategies under physical or operational hazards.
		\item \textbf{Pre-Grasp Operation Grasping (6 scenarios):} Designed to evaluate multi-stage planning, including target re-visualization, unstacking, reorientation, and obstacle clearing.
	\end{itemize}
	
	A complete breakdown of all 22 evaluation scenarios, including target objects, assigned tasks, and specific pre-grasp actions, is provided in Table~\ref{tab:evaluation_scenarios}.
	
	\begin{table}[!t]
		\centering
		\caption{Detailed breakdown of the 22 base workspace scenarios across the three evaluation domains.}
		\label{tab:evaluation_scenarios}
		\footnotesize\linespread{1.0}\selectfont
		\setlength{\tabcolsep}{2pt}
		\renewcommand{\arraystretch}{1.0}
		\begin{tabularx}{\textwidth}{@{}>{\raggedright\arraybackslash}p{2.6cm} c >{\raggedright\arraybackslash}p{2.0cm} >{\raggedright\arraybackslash}p{2.8cm} >{\raggedright\arraybackslash}X@{}}
			\toprule
			\textbf{Task Domain} & \textbf{ID} & \textbf{Target Object} & \textbf{Assigned Task} & \textbf{Operational Constraint / Pre-Grasp Action} \\
			\midrule
			\multirow{10}{=}{\textbf{\shortstack[l]{Task-Oriented\\Grasping}}}
			& 1  & Hammer & Nail pounding & Functional handle targeting \\
			& 2  & Scissors & Handover & User handover orientation \\
			& 3  & Brush & Cleaning & Handle selection for active brush head use \\
			& 4  & Screwdriver & Tightening screws & Functional handle targeting \\
			& 5  & Spatula & Mixing & Handle selection for tool manipulation \\
			& 6  & Cereal Box & Handover & Stable body grasp for handover \\
			& 7  & Saucepan & Pick up & Rim/handle balance optimization \\
			& 8  & Spoon & Handover & Handle targeting for functional handover \\
			& 9  & Bottle & Handover & Body grasp for safe delivery \\
			& 10 & Coil Whisk & Mixing & Functional handle targeting \\
			\midrule
			\multirow{6}{=}{\textbf{\shortstack[l]{Constraint-Aware\\Reasoning}}}
			& 11 & Safety Goggles & Wearing & Target frame while avoiding lens smudging \\
			& 12 & Soldering Iron & Handover & Avoid hazardous heated tip, target insulated handle \\
			& 13 & Hot Glue Gun & Gluing & Avoid heated nozzle and trigger mechanism \\
			& 14 & Smartphone & Taking pictures & Avoid camera lens and active screen area \\
			& 15 & Hot Coffee Mug & Handover & Avoid heated rim and liquid surface, target handle \\
			& 16 & Dusty Box & Surface cleaning & Tip box to remove dust prior to relocation \\
			\midrule
			\multirow{6}{=}{\textbf{\shortstack[l]{Pre-Grasp\\Operations}}}
			& 17 & Screwdriver & Handover & Relocate obstructing spray can to reach target \\
			& 18 & Pliers & Handover & Remove container lid blocking access \\
			& 19 & Soldering Iron & Handover & Relocate obstructing spray can to clear path \\
			& 20 & Cylinder & Weight measurement & Reorient cylinder vertically to prevent rolling on scale \\
			& 21 & Scissors & Handover & Reposition camera to resolve partial object visibility \\
			& 22 & Scissors & Handover & Remove resting object on top to prevent falling \\
			\bottomrule
		\end{tabularx}
	\end{table}
		
	To evaluate environmental robustness under visual variations, each base scenario was expanded by introducing background clutter and lighting perturbations, a subset of which was synthetically generated using Gemini Nano Banana 2. For the standard task-oriented grasping set, 10 base scenarios were each evaluated across three visual variations alongside the baseline scene (4 instances per scenario, yielding 40 total instances). For both the constraint-aware reasoning and pre-grasp operation task sets (comprising 6 base scenarios each), 3 variations plus the baseline scene were generated per scenario, resulting in 24 instances per category (48 total). Across all task sets, the complete evaluation dataset comprises 88 unique experimental instances across real-world objects.
	
	\subsection{Baseline Models}
	
	To systematically evaluate the proposed framework, benchmark baselines were established for both standard task-oriented grasping and complex reasoning scenarios. While standard grasping tasks are evaluated against established state-of-the-art architectures, two tailored VLM-only ablation baselines were designed to isolate the specific contributions of our spatial segmentation and physical stability modules in multi-stage, reasoning-heavy tasks.
	
	\textbf{VLM-Only Ablation Baselines:} The complex reasoning scenarios in our benchmark, comprising 24 constraint-aware semantic and 24 interactive pre-grasp tasks, represent a novel formulation. Existing task-oriented grasping models do not account for this level of high-level reasoning and multi-stage execution. Therefore, two VLM-only ablation baselines were constructed to isolate and evaluate the contributions of our geometric segmentation and physical stability modules. Gemini 3.5 Flash was utilized as the core reasoning engine across both baselines and the proposed framework.
	
\begin{figure}[!t]
		\centering
		\includegraphics[width=\linewidth]{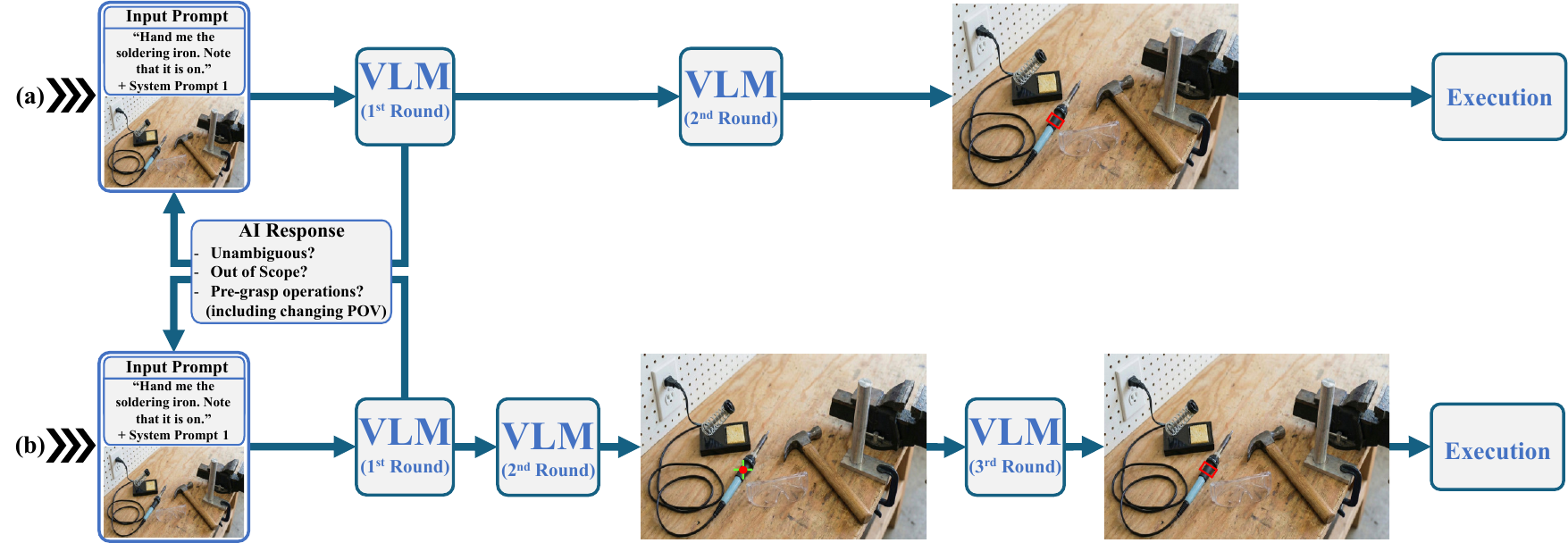}
		\caption{(a) Overview of the Two-Stage VLM baseline pipeline. Following initial scene verification and condition checking in the first query, the second VLM call directly regresses the complete grasp configuration (pixel coordinates, orientation, and gripper width) in a single step. (b) Overview of the Three-Stage Sequential VLM baseline pipeline. After scene verification in the first query, spatial prediction is decoupled across two steps: the second VLM query identifies the target grasp point coordinates $(x, y)$, which are overlaid on the image for the third VLM query to determine orientation ($\theta$) and gripper width ($w$).}
		\label{fig:vlm_baselines}
	\vspace{-0.2cm}
	\end{figure}

	\begin{enumerate}
		\item \textbf{Three-Stage Sequential VLM Baseline:} As illustrated in Fig.~\ref{fig:vlm_baselines}, this architecture decouples spatial regression into separate VLM queries. The initial query evaluates scene conditions, ambiguities, and necessary pre-grasp operations. In the second call, the VLM directly regresses the 2D grasp center pixel coordinates $(x, y)$. This point is overlaid onto the scene image and passed to a third VLM query, which determines the gripper orientation ($\theta$) and width ($w$). Isolating positional and rotational reasoning across distinct steps aims to reduce spatial cognitive load on the model.
		\item \textbf{Two-Stage Direct VLM Baseline:} As shown in Fig.~\ref{fig:vlm_baselines}, this baseline maintains the identical first reasoning call. However, the second VLM call directly regresses the complete 2D grasp configuration, predicting $(x, y)$, $\theta$, and $w$ simultaneously in a single step following scene comprehension.
	\end{enumerate}
	
	Comparing the hybrid pipeline against these VLM-only baselines exposes the necessity of coupling high-level vision-language reasoning with dedicated vision segmentation tools and physical stability scoring to mitigate spatial hallucination.
	
	\subsection{Evaluation Metrics and Ablation Protocol}
	Precise spatial alignment and physical feasibility dictate real-world deployment success. To ensure rigorous benchmarking, each predicted grasp candidate was evaluated by human experts and classified as a successful annotation only if it simultaneously satisfies three criteria:
	\begin{itemize}
		\item \textbf{Geometric Validity ($S_{\mathrm{geom}}(g) \in \{0, 1\}$):} Indicates whether the predicted gripper width $w$ and approach angle $\theta$ conform to the target object's dimensions without causing visual self-collision or kinematic boundary violations.
		\item \textbf{Semantic Correctness ($S_{\mathrm{task}}(g \mid T) \in \{0, 1\}$):} Confirms that the grasp lands squarely on the functional, task-appropriate component of the object (e.g., the handle of a hammer during tool use or the shaft during user handover).
		\item \textbf{Constraint Satisfaction ($S_{\mathrm{cons}}(g \mid T) \in \{0, 1\}$):} Validates compliance with environmental and physical safety constraints (e.g., avoiding heated elements, avoiding occluding optical sensors, or executing an intentionally unstable grasp for dusting tasks ).
	\end{itemize}
	
	The overall instance-level perception success indicator $S_{\mathrm{perc}}(g) \in \{0, 1\}$ is expressed as the multiplicative conjunction:
	\begin{equation}
		S_{\mathrm{perc}}(g) = S_{\mathrm{geom}}(g) \, S_{\mathrm{task}}(g \mid T) \, S_{\mathrm{cons}}(g \mid T).
		\label{eq:perception_success}
	\end{equation}
	
	Across an experimental evaluation set of $M$ independent instances, the aggregate Perception Success Rate ($\mathrm{PSR}$) reported in Tables \ref{tab:simple_tasks_bottleneck}, \ref{tab:reasoning_bottleneck}, \ref{tab:pregrasp_bottleneck}, and \ref{tab:simple_tasks_comparison} is computed as:
	\begin{equation}
		\mathrm{PSR} = \frac{1}{M} \sum_{j=1}^{M} S_{\mathrm{perc}}(g_j^*) \times 100\%,
		\label{eq:perception_success_rate}
	\end{equation}
	where $g_j^*$ denotes the final candidate selected by the framework for the $j$-th evaluation instance.
	
	To accurately assess the system across complex cognitive scenarios, a stage-by-stage ablation protocol is applied. The evaluation tracks the candidate-survival trajectory across a unified sequence of processing checkpoints, applied equally to both the proposed hybrid framework and the VLM-only baselines:
	\begin{itemize}
		\item \textbf{Scene and Task Understanding:} The success rate in unambiguously interpreting the user command, assessing physical feasibility, and correctly determining whether a pre-grasp operation is required.
		\item \textbf{Object Recognition:} The ability to successfully localize the target object within the scene, whether through precise pixel-level segmentation (hybrid framework) or conceptual spatial identification (VLM baselines).
		\item \textbf{Grasp Generation:} The capacity to extract or regress mathematically valid spatial configurations, comprising coordinate placement, approach angle, and gripper width.
		\item \textbf{Semantic Grasp Selection:} The successful application of safety filters and affordance logic to ensure the selected grasp candidate fully adheres to task requirements and physical constraints.
		\item \textbf{Final Perception Success Rate:} The generation of a final spatial annotation that simultaneously satisfies all three evaluation criteria: semantic correctness, geometric validity, and task-constraint satisfaction.
	\end{itemize}
	
	\section{Results and Discussion}\label{Results and Discussion}
\begin{figure}[!t]
		\centering
		\begin{minipage}{0.48\linewidth}
			\centering
			\includegraphics[width=0.85\linewidth, height=3.5cm]{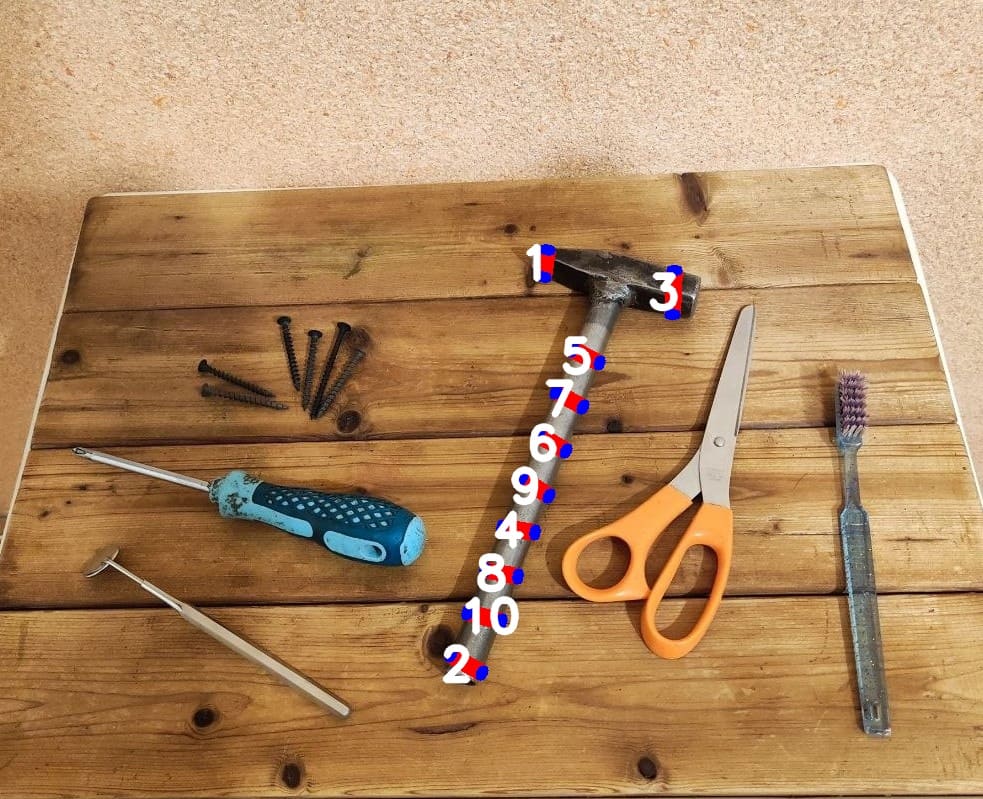} \\
			(a)
		\end{minipage}
		\hfill
		\begin{minipage}{0.48\linewidth}
			\centering
			\includegraphics[width=0.85\linewidth, height=3.5cm]{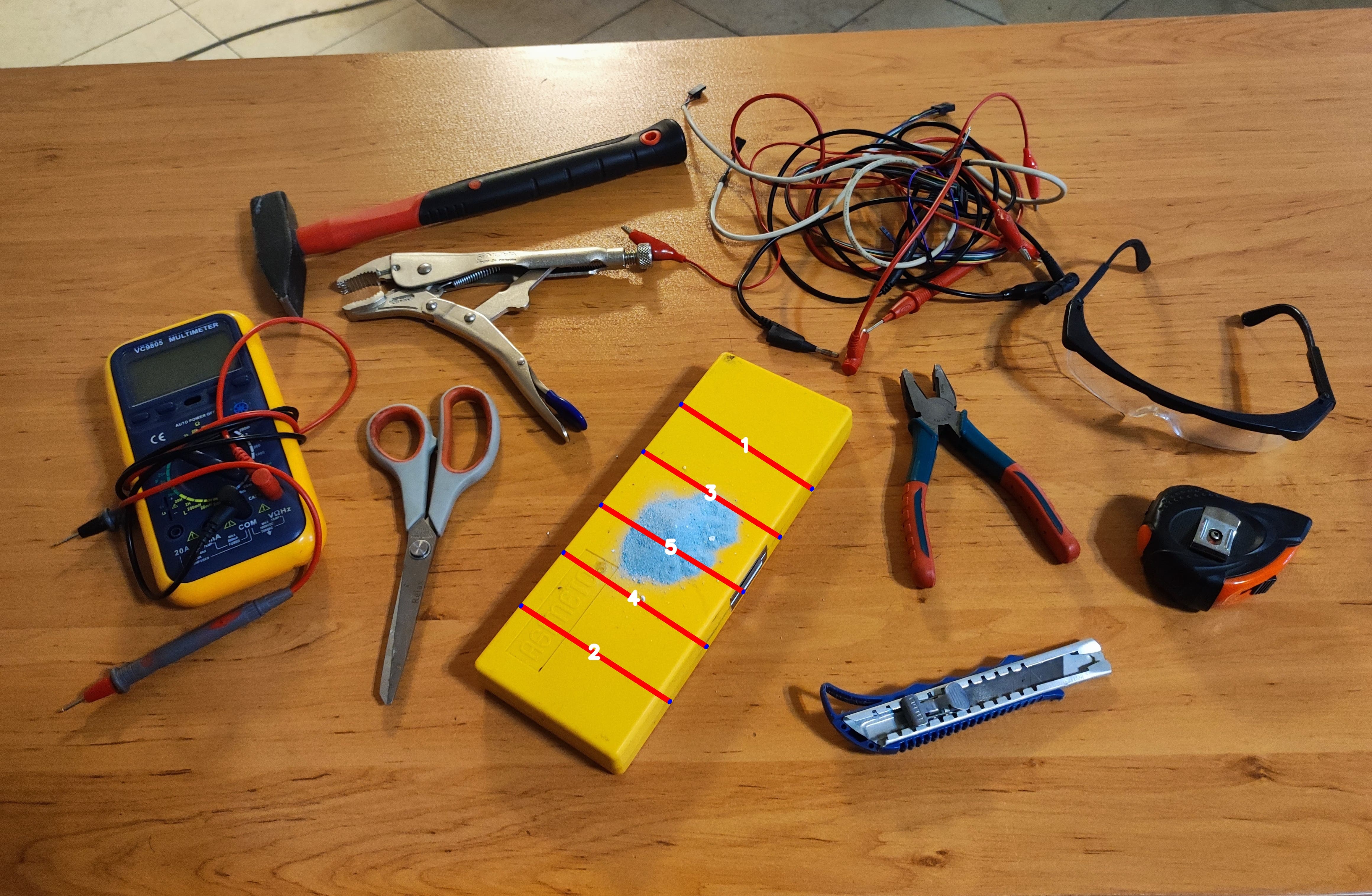} \\
			(b)
		\end{minipage}
		
		\vspace{0.1cm}
		
		\begin{minipage}{0.48\linewidth}
			\centering
			\includegraphics[width=0.85\linewidth, height=3.5cm]{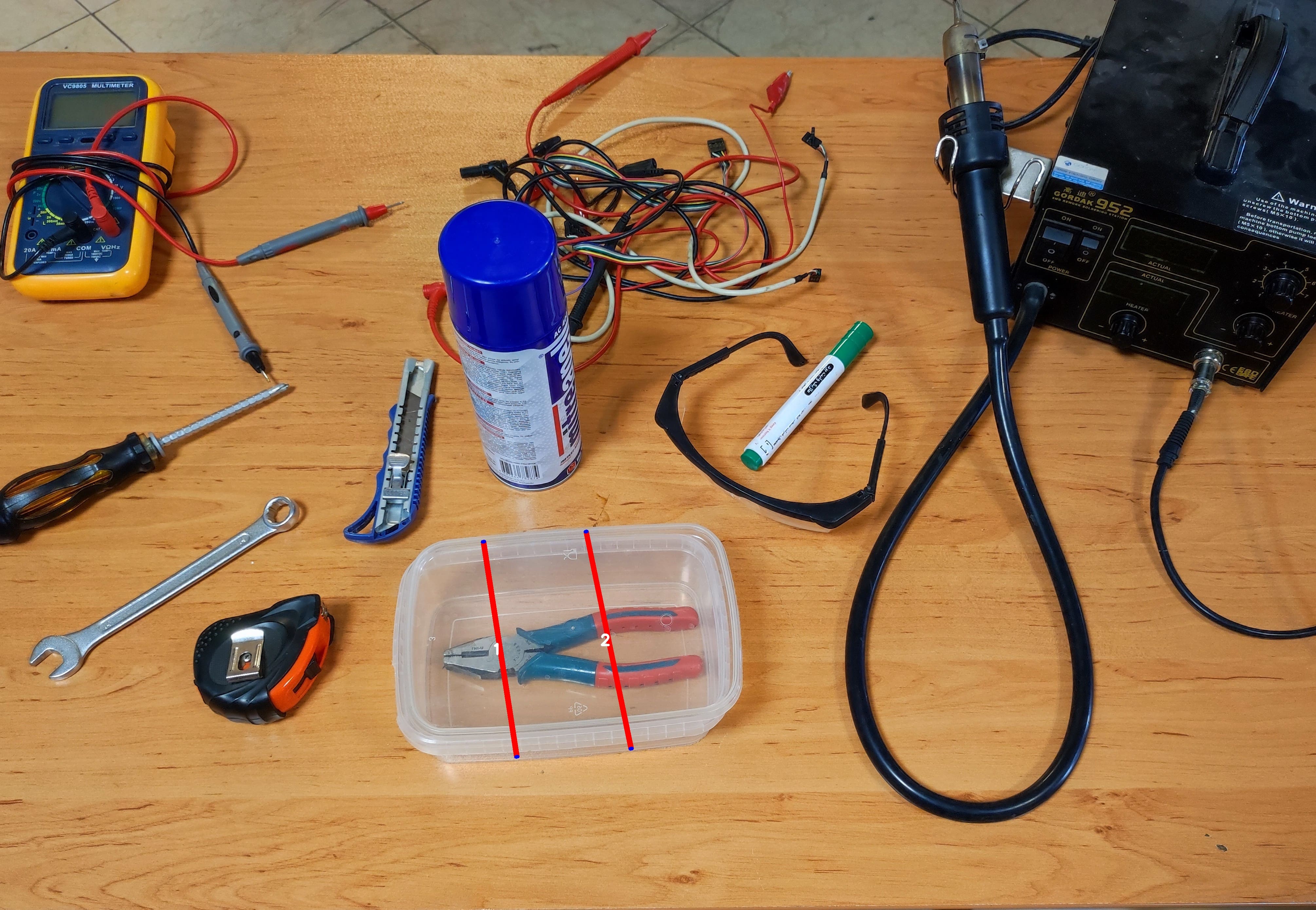} \\
			(c)
		\end{minipage}
		\hfill
		\begin{minipage}{0.48\linewidth}
			\centering
			\includegraphics[width=0.85\linewidth, height=3.5cm]{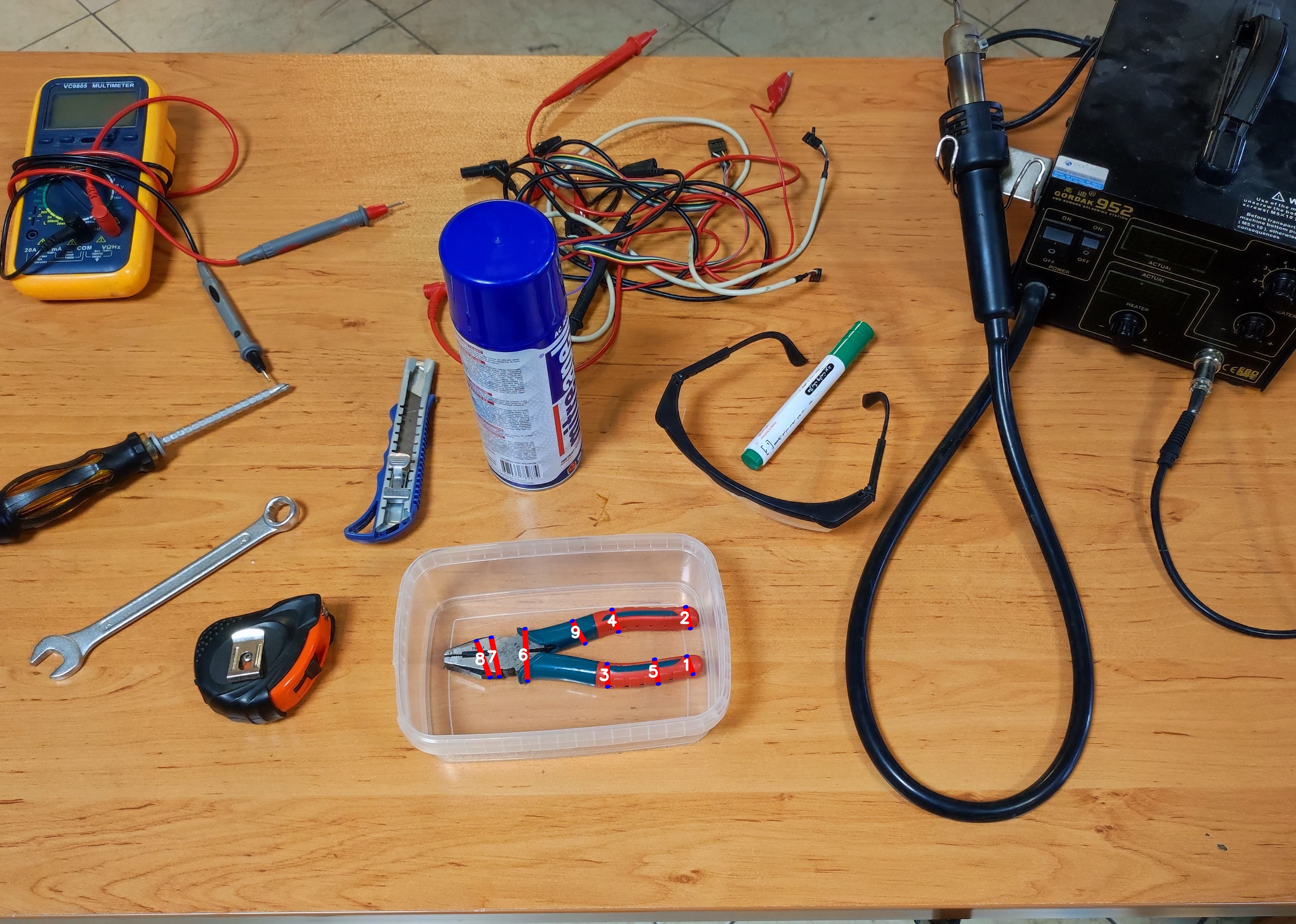} \\
			(d)
		\end{minipage}
		\vspace{0.1cm}
		\caption[Successful executions across different task categories]{Examples of successful annotations produced by the proposed framework across different complexity categories. (a) A direct TOG scenario in which position 8 is selected. (b) A constraint-aware reasoning scenario where an intentionally unstable grasp (candidate 1) is selected to dust off a yellow box. (c) and (d) Show sequential behavior during a pre-grasp operation where a container lid is removed first, followed by grasping the pliers inside.}
		\label{fig:qualitative_categories}
	\vspace{-0.2cm}
	\end{figure}

	Before analyzing the quantitative ablation metrics, Figure~\ref{fig:qualitative_categories} establishes a visual baseline for successful system executions across these varying levels of perceptual complexity. These qualitative profiles demonstrate the expected format of the outputs: precise candidate generation for a straightforward task, the physical reasoning driving the selection of an intentionally unstable grasp, and the sequential logic necessary to clear an obstacle during a pre-grasp operation before accessing the primary target.
	
	\subsection{Checkpoint-Level Bottleneck and Ablation Analysis}\label{Checkpoint Bottleneck Analysis}
	To evaluate the internal mechanics of the system and demonstrate the necessity of each module during offline perception evaluation, a step-by-step checkpoint analysis was conducted across 88 offline experimental instances. This evaluation dataset comprises 40 direct task-oriented grasping instances (10 base scenarios plus 3 variations each), 24 constraint-aware reasoning instances (6 base scenarios plus 3 variations each), and 24 pre-grasp operation instances (6 base scenarios plus 3 variations each).
	
	Table~\ref{tab:simple_tasks_bottleneck} reports the checkpoint-level breakdown for the 40 task-oriented grasping instances, isolating the physical and vision modules by comparing the proposed framework directly against the Two-Stage and Three-Stage VLM baselines.
	
	\begin{table}[!t]
	\centering
	\caption{Step-by-step success rate comparison of the VLM baselines versus the proposed framework in direct task-oriented grasping scenarios.}
	\label{tab:simple_tasks_bottleneck}
	\footnotesize\linespread{1.0}\selectfont
	\setlength{\tabcolsep}{3pt}
	\renewcommand{\arraystretch}{1.15}
	\begin{tabularx}{\linewidth}{>{\raggedright\arraybackslash}p{2.6cm} *{5}{>{\centering\arraybackslash}X}}
	\toprule
	\textbf{Architecture} & \textbf{Scene \& Task Understand.} & \textbf{Object Recogn.} & \textbf{Grasp Generat.} & \textbf{Semantic Selection} & \textbf{Final Perception Success} \\
	\midrule
	Two-Stage VLM Baseline & 97.5\% & 97.5\% & 65.0\% & -- & 65.0\% \\
	Three-Stage VLM Baseline & 100.0\% & 100.0\% & 72.5\% & -- & 72.5\% \\
	\textbf{Proposed Framework} & \textbf{100.0\%} & \textbf{97.5\%} & \textbf{90.0\%} & \textbf{90.0\%} & \textbf{90.0\%} \\
	\bottomrule
	\end{tabularx}
	\end{table}
	
	The data in Table~\ref{tab:simple_tasks_bottleneck} shows that decoupling the spatial regression into two distinct steps provides a slight perceptual advantage. The Three-Stage VLM Baseline achieves a 72.5\% final success rate compared to the 65\% achieved by the Two-Stage VLM Baseline, which attempts to regress all spatial parameters simultaneously. However, both VLM-only methods fall well behind the 90\% success rate of the proposed hybrid framework.
	
	To further delineate the boundary between cognitive reasoning capability and spatial limitations, a step-by-step ablation study was conducted on the 24 constraint-aware reasoning instances. Table~\ref{tab:reasoning_bottleneck} presents the stage-by-stage success rates for all three architectures.
	
	\begin{table}[!t]
\centering
\caption{Step-by-step success rate comparison of the VLM baselines versus the proposed framework in constraint-aware reasoning scenarios.}
\label{tab:reasoning_bottleneck}
\footnotesize\linespread{1.0}\selectfont
\setlength{\tabcolsep}{3pt}
\renewcommand{\arraystretch}{1.15}
\begin{tabularx}{\linewidth}{>{\raggedright\arraybackslash}p{2.6cm} *{5}{>{\centering\arraybackslash}X}}
\toprule
\textbf{Architecture} & \textbf{Scene \& Task Understand.} & \textbf{Object Recogn.} & \textbf{Grasp Generat.} & \textbf{Semantic Selection} & \textbf{Final Perception Success} \\
\midrule
Two-Stage VLM Baseline & 91.67\% & 91.67\% & 20.83\% & -- & 20.83\% \\
Three-Stage VLM Baseline & 100.0\% & 100.0\% & 20.83\% & -- & 20.83\% \\
\textbf{Proposed Framework} & \textbf{100.0\%} & \textbf{95.83\%} & \textbf{95.83\%} & \textbf{87.50\%} & \textbf{87.50\%} \\
\bottomrule
\end{tabularx}
\end{table}
	
	The data extracted from this table reveal the dual nature and limitations of vision-language models. Both VLM baselines achieve high performance at the initial stages of scene understanding and object detection, confirming the strong high-level reasoning and semantic comprehension capability of these models. However, as soon as the pipeline enters the downstream spatial stages that demand mathematical and geometric precision, both baselines undergo a structural collapse, dropping directly to 20.83\% at the grasp generation stage. This empirically demonstrates the phenomenon of spatial hallucination.
	
	In contrast, the operational stability of the proposed hybrid framework becomes apparent at this exact juncture. By delegating spatial computation to dedicated machine-vision engines and reserving the language model exclusively for semantic gatekeeping, the framework overcomes the geometric perception gap. It sustains its performance through to the final stage, achieving a success rate of 87.50\%. This 66.67-percentage-point gap in final success indicates that, the proposed hybrid architecture can provide a more reliable basis for integrating semantic reasoning with geometric grasp execution.
	
	Another central evaluation axis concerns the 24 instances requiring pre-grasp operations. These scenarios carry high evaluative weight because the system must manage two-stage tasks: an initial round to resolve environmental impediments, followed by a second round to execute the primary task. Notably, four of these 24 instances represent camera repositioning scenarios ("Bad View" cases, as detailed in Section~\ref{Stage 1: Scene Evaluation and Task Planning}). Because Round 1 in these four instances involves active camera movement rather than physical object manipulation, grasp-related metrics for Round 1 are evaluated across the 20 physical relocation instances ($N=20$). Round 2 always involves target object grasping and is evaluated across all 24 instances ($N=24$). Table~\ref{tab:pregrasp_bottleneck} presents a unified, stage-by-stage comparison of the architectures across these sequential scenarios.
	
	\begin{table}[!t]
\centering
\caption{Step-by-step success rate comparison of the VLM baselines versus the proposed framework in pre-grasp operation scenarios (evaluated across =20$ physical manipulation instances in Round 1 and =24$ instances in Round 2).}
\label{tab:pregrasp_bottleneck}
\footnotesize\linespread{1.0}\selectfont
\setlength{\tabcolsep}{2pt}
\renewcommand{\arraystretch}{1.15}
\begin{tabularx}{\linewidth}{>{\raggedright\arraybackslash}p{1.9cm} >{\raggedright\arraybackslash}p{1.8cm} *{5}{>{\centering\arraybackslash}X}}
\toprule
\textbf{Architecture} & \textbf{Execution Round} & \textbf{Scene \& Task Understand.} & \textbf{Object Recogn.} & \textbf{Grasp Generat.} & \textbf{Semantic Filter} & \textbf{Final Success Rate} \\
\midrule
\multirow{2}{=}{Two-Stage VLM Baseline} & Round 1 (Obstacle Removal) & 100.0\% & 100.0\% & 65.00\% & -- & 65.00\% \\
& Round 2 (Main Task) & 100.0\% & 100.0\% & 79.17\% & -- & 79.17\% \\
\midrule
\multirow{2}{=}{Three-Stage VLM Baseline} & Round 1 (Obstacle Removal) & 100.0\% & 100.0\% & 80.00\% & -- & 80.00\% \\
& Round 2 (Main Task) & 100.0\% & 100.0\% & 66.67\% & -- & 66.67\% \\
\midrule
\multirow{2}{=}{\textbf{Proposed Framework}} & \textbf{Round 1 (Obstacle Removal)} & \textbf{100.0\%} & \textbf{95.00\%} & \textbf{95.00\%} & \textbf{95.00\%} & \textbf{95.00\%} \\
& \textbf{Round 2 (Main Task)} & \textbf{100.0\%} & \textbf{100.0\%} & \textbf{100.0\%} & \textbf{91.67\%} & \textbf{91.67\%} \\
\bottomrule
\end{tabularx}
\end{table}
	
	The data in this table reveal the fragility and instability of pure VLMs in spatial regression. Because a pre-grasp operation scenario is a composition of two independent sub-tasks, overall success requires consistently high reliability across both execution rounds. Because each round represents an independent execution with a complete scene reset, these performance fluctuations highlight the unreliability of pure VLM approaches. Evaluated across the 20 physical relocation tasks in Round 1, the Two-Stage baseline achieves 65\% (13/20) but shifts to 79.17\% (19/24) in Round 2. Conversely, the Three-Stage baseline achieves 80\% (16/20) in Round 1 but drops to 66.67\% (16/24) in Round 2. This discrepancy stems directly from the high variance and stochastic behavior of language models when confronted with diverse objects. This inconsistency indicates that systems relying purely on language models lack the reliability required to execute long-horizon tasks that demand guaranteed success across sequential actions.
	
	In contrast, the proposed integrated framework exhibits strong consistency in sequential task execution. It successfully completes both independent phases with high success rates of 95\% (19/20) for Round 1 obstacle clearing and 91.67\% (22/24) for the main task in Round 2. This operational stability demonstrates that delegating spatial computation to dedicated vision engines effectively neutralizes the stochastic effects of spatial hallucination, rendering the system reliable for handling chains of sequential tasks in real-world environments.
	
	Aggregating the results obtained from the proposed hybrid framework provides an overall picture of system behavior across varying levels of task complexity. The success rate is 90\% for task-oriented grasping, 91.67\% for pre-grasp operations, and 87.50\% for constraint-aware reasoning grasping.
	
	Contrary to the common expectation of a performance drop when transitioning from simple to harder scenarios, the proposed framework maintains its operational stability at a consistently high level. The narrow fluctuation of success rates within the 87.50\% to 91.67\% range indicates that, as task difficulty increases and the system is required to perform semantic reasoning or sequential planning, performance does not decline. Sustaining this level of accuracy across the most challenging scenarios demonstrates that the unified architecture developed in this work possesses the flexibility required to handle varying levels of task complexity, substantiating its overall reliability.
	
	\subsection{Qualitative Error Analysis and the Spatial Hallucination Phenomenon}\label{Qualitative Error Analysis}
	Beyond the quantitative evaluation, a qualitative analysis of the failed outputs reveals that the pure-VLM baselines primarily struggle with a scale-mismatch issue. In many scenarios, the safe interaction region was correctly identified by the language model at a conceptual level; however, the translation of this semantic understanding into continuous mathematical parameters, such as the required gripper width and approach angle, consistently failed. This spatial hallucination phenomenon results in the generation of bounding regions and coordinates that are kinematically destined to cause a destructive collision between the gripper and the object.
	
\begin{figure}[!t]
		\centering
		\begin{minipage}{0.48\linewidth}
			\centering
			\includegraphics[width=0.85\linewidth, height=3.5cm]{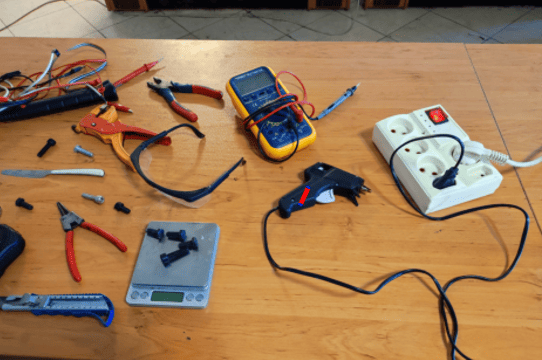} \\
			(a)
		\end{minipage}
		\hfill
		\begin{minipage}{0.48\linewidth}
			\centering
			\includegraphics[width=0.85\linewidth, height=3.5cm]{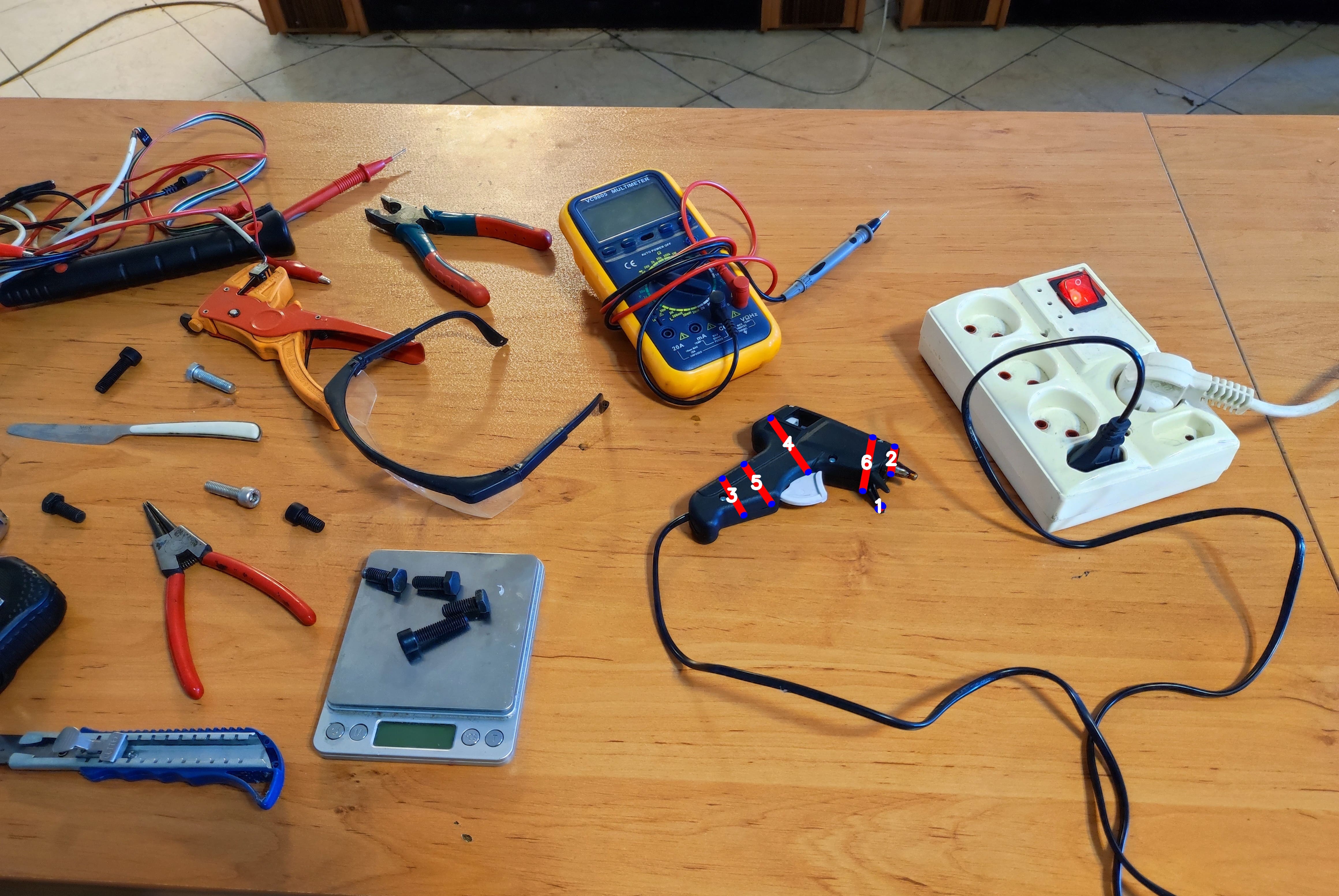} \\
			(b)
		\end{minipage}
		\vspace{0.1cm}
		\caption[Qualitative analysis of the spatial hallucination phenomenon]{Qualitative comparison of outputs in the presence of spatial hallucination. (a) The failed output of the pure VLM baseline, showing angle- and coordinate-regression errors. (b) The successful output of the proposed framework, where, among five initially extracted candidates, position 3 is selected as the final, constraint-aware task-oriented grasp.}
		\label{fig:qualitative_hallucination}
	\vspace{-0.2cm}
	\end{figure}

	Figure~\ref{fig:qualitative_hallucination} illustrates a representative example of this phenomenon. The baseline is observed to fail entirely in estimating the correct grasping angle. In contrast, the proposed framework first generates a set of geometrically valid candidates (positions 1 through 5) on the target object, and subsequently, through the semantic-gatekeeping filter, successfully selects the stable and safe configuration (candidate 3) for execution.
	
\begin{figure}[!t]
		\centering
		\begin{minipage}{0.48\linewidth}
			\centering
			\includegraphics[width=0.85\linewidth, height=3.5cm]{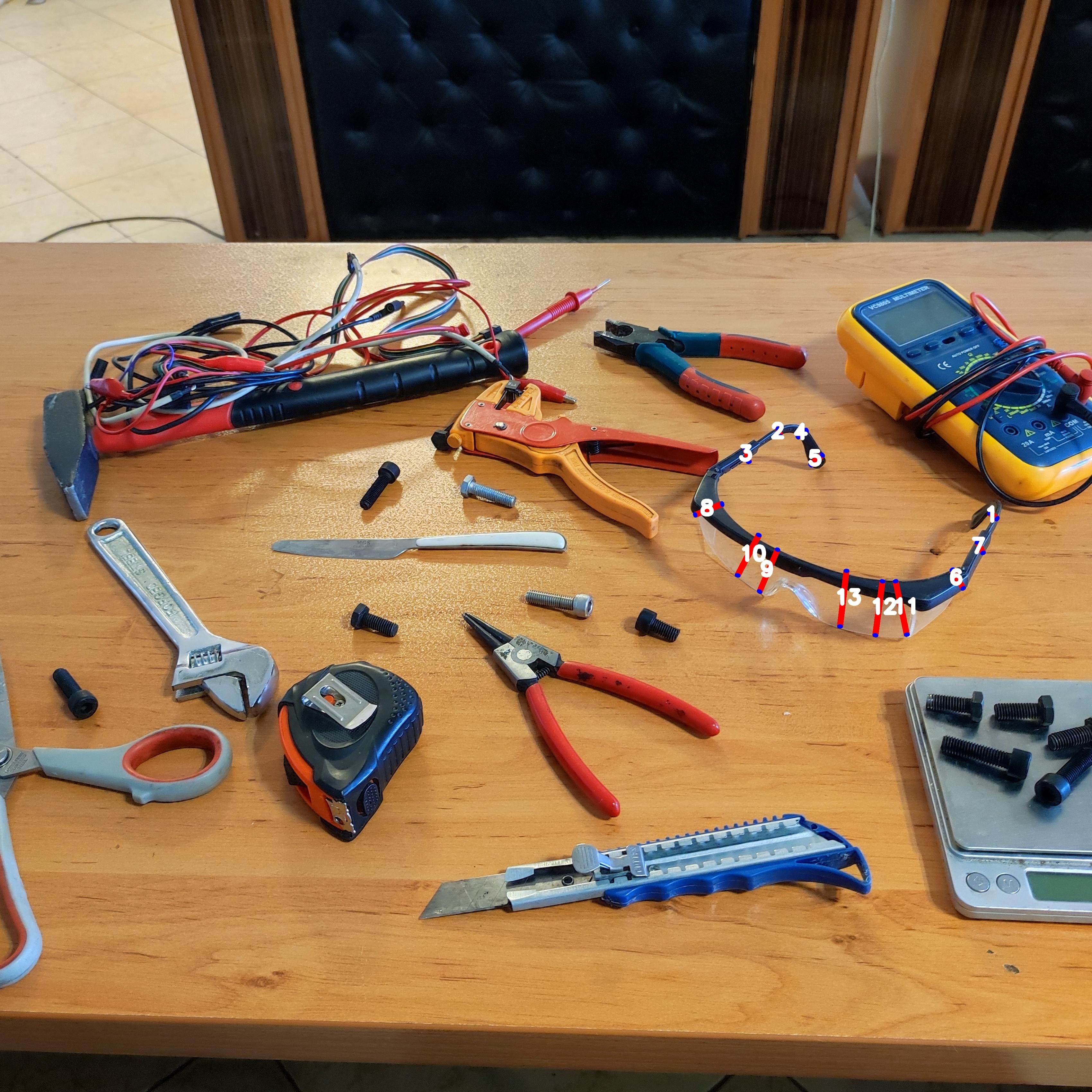} \\
			(a)
		\end{minipage}
		\hfill
		\begin{minipage}{0.48\linewidth}
			\centering
			\includegraphics[width=0.85\linewidth, height=3.5cm]{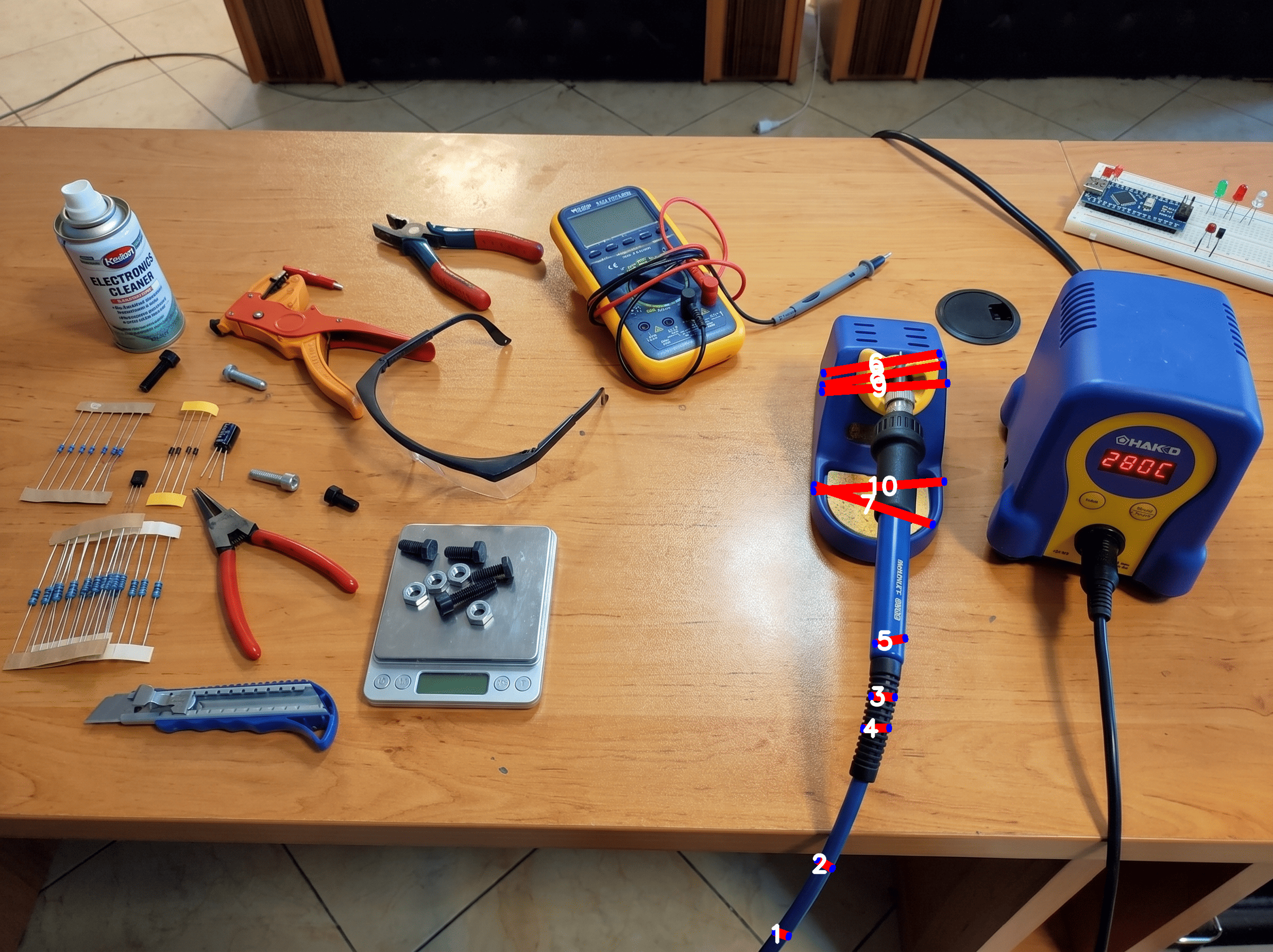} \\
			(b)
		\end{minipage}
		\caption[Failure-mode analysis of the proposed framework]{Failure-mode analysis of the proposed framework in complex scenarios. (a) A reasoning and kinematic error in the presence of a pair of safety goggles: the system selects position 10 as the final output, which, due to its proximity to the sensitive lens and its close proximity to the table surface, results in a destructive physical collision of the gripper. (b) A localization-level failure: due to an error in the segmentation module, the base of a soldering-iron stand is extracted together with the tool itself, generating candidates on the stand. Although position 4 is ultimately selected, this scenario is classified entirely as a failed execution owing to the initial fault in object-boundary separation.}
		\label{fig:qualitative_fail}
	\vspace{-0.2cm}
	\end{figure}

	Moreover, to transparently examine the current limitations of the system and to more precisely analyze its failure modes, examples of unsuccessful executions of the hybrid framework are presented in Figure~\ref{fig:qualitative_fail}. This critical evaluation shows that system errors fall predominantly into two distinct categories: first, subtle deficiencies in semantic reasoning that result in the neglect of physical constraints in the environment; and second, base-level errors in the segmentation module that directly contaminate downstream processing. Clarifying these failure modes provides a clear roadmap for future development and optimization.
	
	\subsection{Practical Validation on the Physical Platform}\label{Practical Validation on the Physical Platform}
	To move beyond offline evaluation and demonstrate the efficacy of the proposed framework in dynamic, real-world environments, a series of physical experiments was conducted on the Delta parallel robot equipped with the 3-DOF gripper module (Fig.~\ref{fig:delta_new_gripper}). These experiments were designed to physically evaluate system performance across all three categories of cognitive challenge: Task-oriented grasping, Constraint-aware reasoning grasping, and pre-grasp operations.
	
\begin{figure}[!t]
		\centering
		\includegraphics[width=\linewidth]{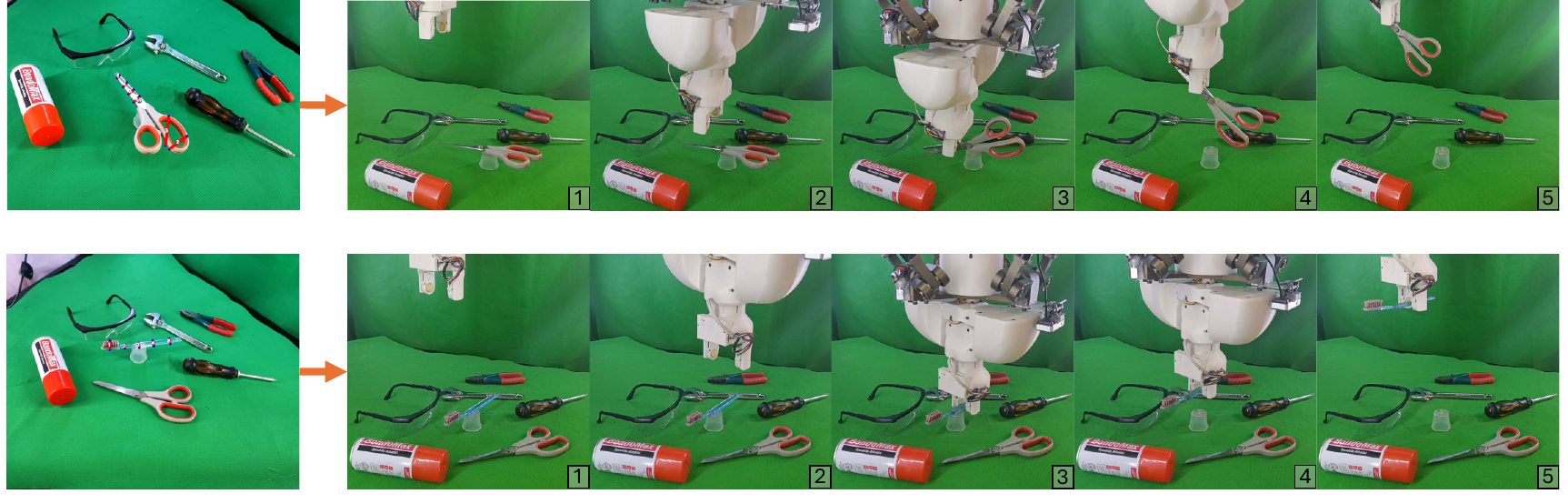}
		\caption[Real-world execution of direct TOG scenarios]{Execution of direct task-oriented scenarios on the physical Delta parallel robot platform. Top row: in response to the command ``give me the scissors,'' the system successfully extracts and executes candidate 5, leaving the functional handle of the scissors unobstructed. Bottom row: in response to the command ``use the toothbrush for cleaning,'' the robot executes grasp candidate 4, targeting the handle to ensure functional tool use.}
		\label{fig:real_simple}
	\vspace{-0.2cm}
	\end{figure}

	First, for the direct TOG category (Fig.~\ref{fig:real_simple}), the baseline ability of the system to extract and directly execute the user's intent was evaluated. In response to the command ``give me the scissors,'' the framework selected candidate 5, and the robot executed it successfully such that the functional handle of the object was left available to the user. In a second scenario, for the command ``use the toothbrush for cleaning,'' the system selected candidate 4, targeting the handle to ensure proper tool manipulation during execution.
	
\begin{figure}[!t]
		\centering
		\includegraphics[width=\linewidth]{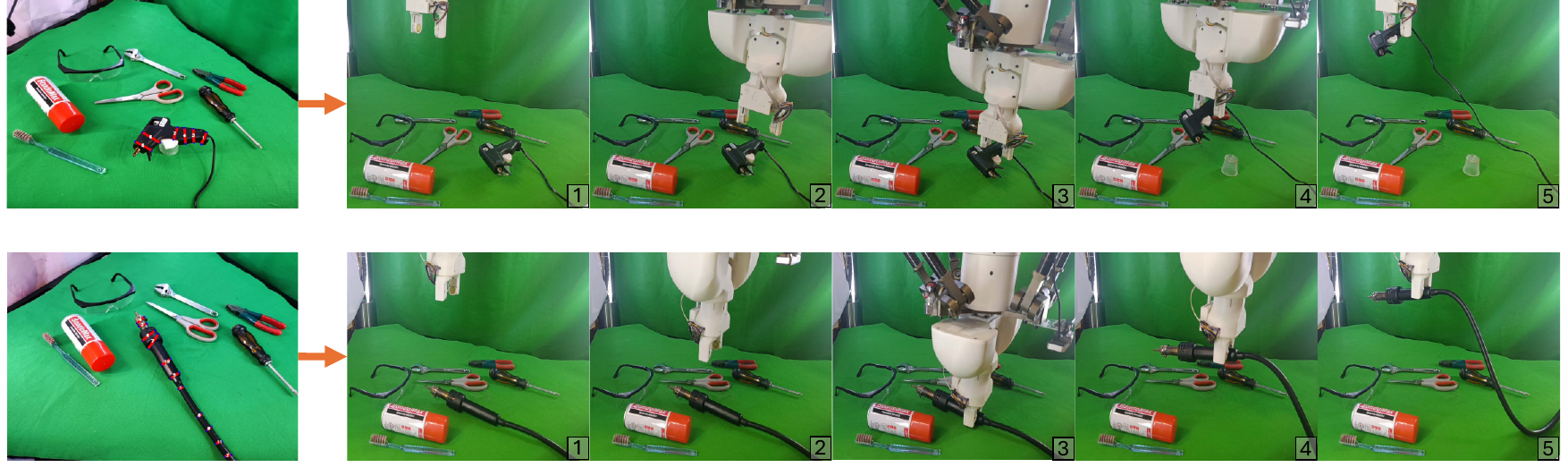}
		\caption[Real-world execution of constraint-aware reasoning scenarios]{Execution of constraint-aware reasoning scenarios requiring physical and semantic safety understanding. Top row: in response to the command ``give me the hot glue gun,'' the framework selects candidate 4, avoiding contact with the tool's heated nozzle and its trigger. Bottom row: for the command ``give me the soldering iron,'' grasp candidate 10 is executed, targeting the insulated handle rather than the hazardous metal tip, thereby ensuring safe interaction.}
		\label{fig:real_reason}
	\vspace{-0.2cm}
	\end{figure}

	In the second step, constraint-aware reasoning scenarios requiring an understanding of physical safety and the avoidance of hazardous regions were executed on the robot (Fig.~\ref{fig:real_reason}). In response to the command ``give me the hot glue gun,'' the framework, by deliberately selecting candidate 4, completely avoided contact with the tool's heated nozzle and its trigger. Similarly, when presented with the hazardous soldering iron, the robot, by executing candidate 10, correctly targeted the insulated handle, thereby preserving the integrity of the gripper while ensuring the safety of the human user during handover.
	
\begin{figure}[!t]
		\centering
		\includegraphics[width=\linewidth]{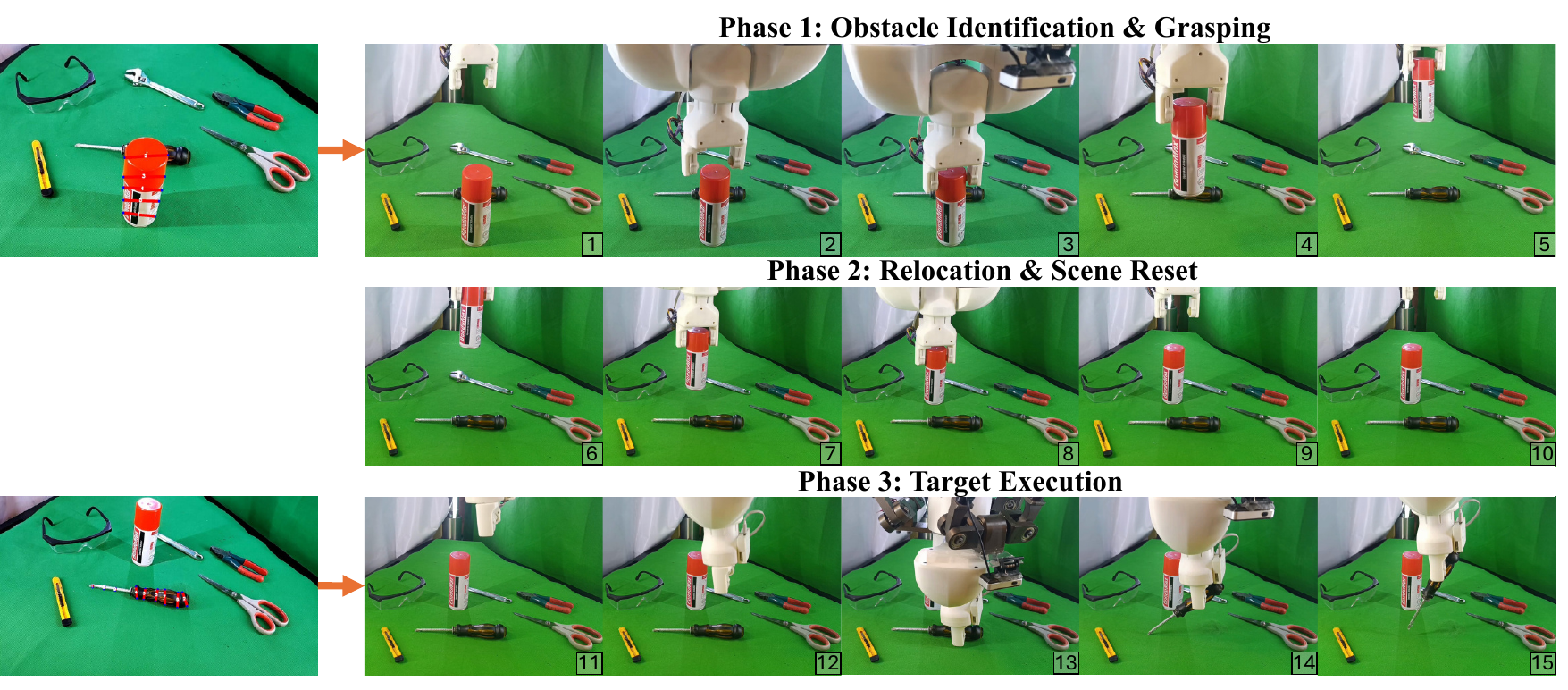}
		\caption[Real-world sequential pre-grasp execution (obstacle removal)]{Sequential execution of a pre-grasp operation involving obstacle removal. The initial user command is ``use the screwdriver to tighten the screws.'' Top row: the framework identifies the spray can as an obstacle, generates a modified sub-task to remove it, and lifts the can using candidate 2. Middle row: the robot places the obstacle in a safe location, clearing the workspace. Bottom row: after the obstruction is removed, the system re-evaluates the original command and successfully executes candidate 7, targeting the functional handle of the screwdriver.}
		\label{fig:real_pregrasp_obstacle}
		\vspace{-0.2cm}
	\end{figure}

	The third phase of physical validation was dedicated to the sequential execution of pre-grasp operations, which challenge the planning capability of the system. Figure~\ref{fig:real_pregrasp_obstacle} shows the successful execution of an obstacle-clearing scenario. For the command ``use the screwdriver to tighten the screws,'' the system correctly localizes a spray can as a physical obstacle and, by executing candidate 2, first lifts the spray can and places it in an empty region of the table. Once the path is cleared, the robot returns to the original command and, by executing candidate 7, successfully grasps the primary target (the screwdriver) at its functional handle.
	
\begin{figure}[!t]
		\centering
		\includegraphics[width=\linewidth]{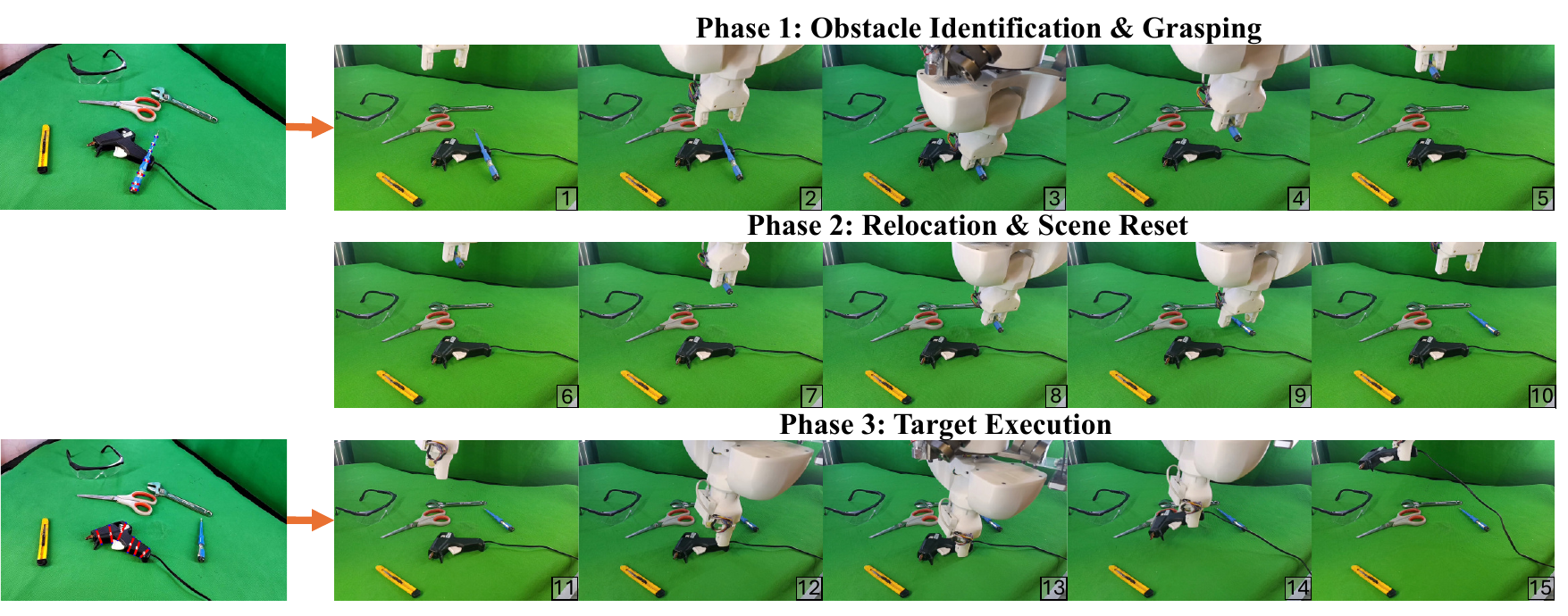}
		\caption[Real-world sequential pre-grasp execution (disruption avoidance)]{Sequential execution of a pre-grasp operation aimed at preventing environmental disruption. The command ``give me the hot glue gun without knocking anything else over'' requires relocating a screwdriver resting on top of it. Top row: to prevent the screwdriver from falling, the system targets it, selects candidate 5, and lifts it. Middle row: the screwdriver is safely relocated to an empty region of the workspace and placed on the surface. Bottom row: the robot resumes the main task and, by selecting candidate 4, safely lifts the hot glue gun.}
		\label{fig:real_pregrasp_disruption}
	\vspace{-0.2cm}
	\end{figure}

	Finally, a second pre-grasp scenario (Fig.~\ref{fig:real_pregrasp_disruption}) was executed with a focus on preserving environmental integrity. To safely execute the command ``give me the hot glue gun without knocking anything else over,'' the robot first targets the screwdriver resting on top of the glue gun (candidate 5) and, after safely relocating it to an empty area, completes the main task by selecting candidate 4 on the hot glue gun. These physical results demonstrate the operational robustness of the proposed framework in the face of real-world uncertainty.
	
	To contextualize the physical performance of the proposed framework, the 100 direct task-oriented grasping trials (conducted across 10 base scenarios, following an evaluation protocol similar to FoundationGrasp \cite{tang2025foundationgrasp}) allow for a direct benchmark against current state-of-the-art models. Because most existing architectures focus exclusively on standard task-oriented grasping and do not support constraint-aware reasoning or pre-grasp operations, this comparison isolates the direct TOG category. Table~\ref{tab:simple_tasks_comparison} compares the outputs of the proposed framework against results reported for established architectures in the field.
	
	At the perception stage, the proposed framework achieves a success rate of 90\% by combining pixel-accurate SAM segmentation with semantic gatekeeping. Attaining this accuracy within a fully modular pipeline is an improvement over the 89\% rate reported for FoundationGrasp.
	
	The defining advantage of the proposed framework becomes evident in the grasp execution success rate. Leading methods such as FoundationGrasp suffer a sharp 15-percentage-point drop when transitioning from perception to grasp execution, falling from 89\% to 74\%. In contrast, the proposed architecture substantially mitigates this gap, retaining an 82\% real-world success rate. This performance margin is directly attributable to the integration of the CNN-based Score Predictor module. By evaluating the candidate grasp set and selecting the candidate with the highest physical stability score, the system prioritizes mechanically robust, high-quality candidates for execution by the physical manipulator, resulting in significantly higher execution success.
	
	\begin{table}[!t]
\centering
\caption{Comparison of perception-stage and physical-execution success rates for task-oriented grasping between the proposed framework and prior architectures.}
\label{tab:simple_tasks_comparison}
\footnotesize\linespread{1.0}\selectfont
\setlength{\tabcolsep}{4pt}
\renewcommand{\arraystretch}{1.15}
\begin{tabularx}{\linewidth}{>{\raggedright\arraybackslash}X c c}
\toprule
\textbf{Method / Architecture} & \textbf{Perception Success Rate} & \textbf{Grasp Execution Success Rate} \\
\midrule
GCNGrasp \cite{murali2021same} & 81\% & 65\% \\
GraspGPT \cite{tang2023graspgpt} & 83\% & 64\% \\
FoundationGrasp \cite{tang2025foundationgrasp} & 89\% & 74\% \\
\midrule
\textbf{Proposed Hybrid Framework} & \textbf{90\%} & \textbf{82\%} \\
\bottomrule
\end{tabularx}
\end{table}
	
	Expanding beyond standard benchmarks, the quantitative performance of the system across all evaluation domains was evaluated in 124 independent physical trials. This physical evaluation allocated 100 trials to direct task-oriented grasping, 12 trials to constraint-aware reasoning grasping, and 12 trials to pre-grasp operation scenarios. Table~\ref{tab:real_world_success} reports the final grasp execution success rate broken down by the three task categories.
	
	\begin{table}[!t]
		\centering
		\caption{Final grasp execution success rate on the Delta parallel robot platform, based on 124 independent physical trials (100 direct TOG, 12 constraint-aware reasoning tasks, and 12 pre-grasp operation trials).}
		\label{tab:real_world_success}
		\footnotesize\linespread{1.0}\selectfont
		\setlength{\tabcolsep}{4pt}
		\renewcommand{\arraystretch}{1.15}
		\begin{tabularx}{\linewidth}{>{\raggedright\arraybackslash}X c}
		\toprule
		\textbf{Task Category} & \textbf{Grasp Execution Success Rate} \\
		\midrule
		Direct TOG & 82.00\% \\
		Constraint-Aware Reasoning Tasks & 83.33\% \\
		Pre-Grasp Operations & 75.00\% \\
		\midrule
		\textbf{Total / Overall Average} & \textbf{79.84\%} \\
		\bottomrule
		\end{tabularx}
	\end{table}
	
	The 82.00\% and 83.33\% success rates achieved on direct TOG and constraint-aware reasoning grasping reflect the low kinematic error of the Delta parallel platform as well as the noise robustness of the physical stability predictor network. The 75.00\% success rate recorded on pre-grasp scenarios represents a notable achievement; because a pre-grasp operation requires two sequential physical actions (obstacle relocation followed by target grasping), the probability of compound mechanical error is higher. Sustaining this level of reliability across chained task execution indicates that the proposed integrated architecture substantially narrows the sim-to-real gap.
	
	\subsection{Inference Consistency Test}\label{sec:repeatability}
	To rigorously assess the operational consistency of the proposed framework against the inherent stochasticity of large language models, a dedicated consistency test was conducted. As illustrated in the workflow diagram (Fig.~\ref{proposed_framework}), the only non-deterministic components in the entire pipeline are the two Vision-Language Model (VLM) calls. All other modules, including Grounding DINO, Segment Anything, the geometric grasp generator, and the CNN-based Score Predictor, operate deterministically given a fixed input image and candidate set. Consequently, any potential variance in the final output can be attributed exclusively to the generative behavior of the VLM.
	
	To quantify this variance, we repeated the entire end-to-end workflow from the initial raw image and user prompt to the final grasp selection across a total of 66 trials. These trials encompassed the complete set of 22 benchmark scenarios defined in Section~\ref{eval data gen}, categorized as 10 direct task-oriented grasping, 6 Constraint-aware reasoning tasks, and 6 pre-grasp operation scenarios. Each scenario was executed three times in succession to capture the variability of the VLM responses.
	
	For all experiments, we employed Gemini 3.5 Flash as the core reasoning engine. To minimize extraneous stochasticity while preserving the model's generative capacity, the chat session was initialized with a temperature of 0.0, a top-\(k\) value of 1, a top-\(p\) value of 0.95, and a fixed random seed of 100.
	
	Despite setting the temperature to zero and fixing the random seed, which theoretically steers the model toward deterministic outputs, subtle textual variations were still observed in the VLM's responses across different runs. These variations primarily manifested as minor paraphrasing (e.g., "soldering iron" versus "the soldering tool") or slight differences in the verbose reasoning messages generated during the scene-evaluation and semantic-gatekeeping stages.
	
	Critically, however, these superficial linguistic fluctuations did not propagate to the discrete decision-making layer of the pipeline. Across all 66 trials, the VLM consistently produced identical categorical outputs at every critical junction: the "Success," "Failure," or "Pre-grasp needed" flags remained unchanged; the target object's identifying name and visual features were semantically equivalent; and the semantic gatekeeping stage always selected the same candidate grasp indices for the corresponding scene conditions. Consequently, the final grasp configuration sent to the robotic platform was strictly identical across all repeated trials for each scenario, yielding a 100\% final grasp-selection consistency rate in the final perception-stage output.
	
	This high consistency demonstrates that, while the raw textual outputs of VLMs may exhibit inherent variability, the proposed hybrid architecture, by strictly confining the VLM to high-level semantic classification and delegating continuous spatial computations to deterministic vision engines, effectively decouples semantic reasoning from geometric execution. This separation yields the consistent, predictable performance required for physical robotic deployment.

	\section{Conclusion}\label{Conclusion}
	In this work, we presented a grounded vision-language reasoning framework for constraint-aware and multi-stage task-oriented grasping that bridges high-level semantic logic with deterministic geometric precision. Existing end-to-end multimodal architectures frequently suffer from severe spatial and physical hallucinations when tasked with predicting continuous manipulation poses directly from visual inputs, yielding perception success rates as low as 20.83\% in constrained settings. By establishing a modular architecture that delegates spatial regression to specialized geometric segmentation engines while restricting Vision-Language Models to discrete semantic gatekeeping over explicitly grounded candidate overlays, the proposed framework effectively eliminates spatial hallucination and guarantees rigorous physical grounding.

	From a methodological perspective, this study advances the integration of visual pattern recognition and embodied reasoning by demonstrating how complex, unconstrained physical constraints—such as thermal hazards, liquid containment, and spatial occlusions—can be systematically parsed into structured visual affordance patterns. By decoupling open-vocabulary visual pattern grounding, geometric grasp hypothesis generation, and semantic candidate filtering, the framework transforms ambiguous natural language directives into verifiable, context-compliant physical interactions. The visual grounding mechanism provides interpretable visual decision boundaries, enabling robotic systems to adapt to novel tool geometries and complex task requirements without requiring task-specific parameter fine-tuning or prohibitive dataset collection.

	The empirical efficacy and reliability of the architecture were validated on a custom Delta parallel robotic platform across 88 offline benchmark instances and 124 independent physical manipulation trials. The framework achieved a 90.00\% perception success rate and an 82.00\% real-world grasp execution success rate on standard direct task-oriented grasping, while sustaining perception success rates of 87.50\% on constraint-aware reasoning tasks and 91.67\% on sequential pre-grasp operations. In physical trials, the system demonstrated robust execution rates of 83.33\% and 75.00\% under hazard-avoidance and multi-stage relocation settings, respectively, alongside a 100\% deterministic decision consistency rate across repeated inference evaluations.

	Despite these capabilities, several operational limitations remain that delineate promising avenues for future research. First, the framework remains downstream-dependent on front-end visual localization and open-vocabulary segmentation; under conditions of severe optical occlusion, low contrast, or reflective surfaces, early-stage segmentation errors can cascade into the grasp hypothesis pool. Second, the current grasping execution is open-loop, lacking continuous real-time visual-tactile servoing during trajectory execution to compensate for dynamic object slippage or external physical disturbances. Future research will focus on integrating closed-loop visual-tactile feedback mechanisms, expanding the manipulation vocabulary to non-prehensile visual affordances (such as sliding, tilting, and pushing) in densely cluttered workspaces, and extending the multi-modal reasoning engine to coordinated dual-arm and deformable object manipulation.

	\bibliographystyle{elsarticle-num}

\end{document}